\documentclass[lettersize,journal]{IEEEtran}

\usepackage{amsfonts}
\usepackage{array}
\usepackage[caption=false,font=normalsize,labelfont=sf,textfont=sf]{subfig}
\usepackage{textcomp}
\usepackage{stfloats}
\usepackage{url}
\usepackage{verbatim}
\usepackage{graphicx}
\def\BibTeX{{\rm B\kern-.05em{\sc i\kern-.025em b}\kern-.08em
    T\kern-.1667em\lower.7ex\hbox{E}\kern-.125emX}}
\usepackage{balance}
\usepackage[hidelinks]{hyperref}

\usepackage{microtype}
\usepackage{graphicx}
\usepackage{subcaption}
\usepackage{booktabs} 

\usepackage{amsmath}
\usepackage{amssymb}
\usepackage{mathtools}
\usepackage{amsthm}
\usepackage{booktabs}
\usepackage{multirow}
\usepackage{algorithm}
\usepackage{algpseudocode}
\algrenewcommand\algorithmicrequire{\textbf{Input:}}
\algrenewcommand\algorithmicensure{\textbf{Output:}}

\newtheorem{theorem}{Theorem}[section]

\newtheorem{definition}[theorem]{Definition}

\begin{document}
\title{Multiobjective preference approach to complementary low light image enhancement for object detection}
\title{Preference-guided Pareto enhancement for complementary low-light object detection}

\author{Augustina Chidinma Amakor\\
\and
Sebastian Peitz\\
Paderborn University\\
Warburger Str. 100, 33098 Paderborn, Germany\\
{\tt\small \{augustina.chidinma.amakor,sebastian.peitz\}@uni-paderborn.de}
}

\author{
    Augustina C. Amakor,
    Sebastian Peitz
    \thanks{Augustina C. Amakor and Sebastian Peitz  are with the Scientific Machine Learning Group at the Department of Computer
    Science, Paderborn University, Paderborn, Germany
    (e-mail: augustina.chidinma.amako@uni-paderborn.de; sebastian.peitz@uni-paderborn.de).}%
}

\newcommand{\speitz}[1]{\textcolor{red}{SP: #1}}

\maketitle

\begin{abstract}
Low-light image enhancement usually produces single enhanced images, although different enhancement trade-offs may preserve complementary object information. We propose a detector-aware multiobjective framework that formulates a lightweight zero-reference light- and contrast-enhancement (LE-CE) network as a six-objective problem and uses preference-guided Pareto exploration to generate multiple representations of the same low-light image. Rather than combining the objectives through fixed scalarization and varying only the target exposure, as in the matched multi-exposure baseline, our framework retains the objectives separately and varies their prioritization while preserving detection as a common objective across representations.  We additionally introduce a validation-guided procedure for selecting a compact, dataset-specific subset of the Pareto representations. Experiments on ExDark, DarkFace, and LLVIP show that the Pareto family achieves higher beyond-Raw and family-exclusive object recovery than the Exposure family and produces higher fused YOLO11n $\mathrm{mAP}_{50}$ and $\mathrm{mAP}_{50:95}$, while evaluation with RT-DETR-L further shows that the representations retain utility beyond the detector architecture used to guide enhancement. Although improvements over Raw-only detection are dataset-dependent, the results demonstrate that preference-directed multiobjective enhancement provides complementary object information for low-light object detection.
\end{abstract}

\begin{IEEEkeywords}
low-light enhancement, Multiobjective, detector-aware, Pareto, trade-offs, complementary, detection.
\end{IEEEkeywords}

\section{Introduction}
\label{intro}
Low-light conditions substantially degrade image visibility and compromise object detection by weakening object boundaries, suppressing fine details, and introducing noise. Although low-light image enhancement (LLIE) methods can improve illumination and perceptual quality, the enhancement that appears visually preferable is not necessarily the one that preserves the information most useful for detecting objects. This distinction is particularly important in real-world settings, where well-exposed reference images are often unavailable and enhancement is evaluated through its effect on downstream tasks.
A major difficulty in LLIE is that its objectives are inherently conflicting. Increasing illumination may amplify noise, while improving contrast or color consistency can alter local details, distort appearance, or blur object boundaries. Consequently, optimizing for a single preferred enhancement may favor some image properties at the expense of others. Multiobjective optimization offers a natural framework for representing these trade-offs by producing solutions corresponding to different points on the Pareto front.
However, existing LLIE studies generally evaluate enhancement solutions according to image-quality measures or aggregate detection accuracy. They do not explicitly examine whether representations generated by different Pareto solutions preserve complementary object information for downstream detection. This raises a central question if objective-diverse Pareto representations enable the recovery of complementary sets of objects beyond those recovered from a single enhanced representation.

To address this problem, we introduce a detector-aware multiobjective framework that generates several enhanced representations of the same low-light image. A lightweight zero-reference curve-estimation network is adopted to keep representation generation efficient and avoid paired well-exposed references. Rather than combining enhancement and detection criteria into one fixed objective, our framework uses preference-guided Pareto exploration \cite{Amakor2026} to obtain representations corresponding to different enhancement trade-offs while retaining detection guidance.
The resulting representations are evaluated according to the objects recovered by the detector, rather than image quality or aggregate detection accuracy alone. Their predictions are analyzed individually and in combination, to determine whether different Pareto trade-offs enable complementary object recovery. A matched multi-exposure baseline (Exposure), which combines the same objectives through fixed scalarization, is used to distinguish preference-directed objective diversity from diversity obtained by varying only the target exposure.

More broadly, this framework connects two research directions that existing studies have largely treated separately. Multiobjective
methods focus on obtaining trade-off solutions, whereas multi-representation detection methods generally obtain diversity through exposure settings, enhancement experts, or preprocessing variants. Despite progress in both directions, limited attention has been given to generating detector-aware representations from predefined objective preferences and evaluating their object-level
complementarity before prediction fusion. The main contributions of this study are:
\begin{itemize}
    \item A lightweight zero-reference LE-CE architecture that separates light and contrast enhancement and uses noise-aware, content-dependent fusion to control their interaction.

    \item A detector-aware six-objective formulation that retains the enhancement and detection losses as separate objectives, allowing different enhancement trade-offs to be explored while preserving detection guidance.

    \item The application of preference-guided Pareto exploration procedure that generates a controlled set of objective-diverse, detector-aware representations from an initial Pareto-critical solution.

    \item A validation-guided procedure for selecting a compact, dataset-specific subset of the generated representations, providing a lower-cost alternative to complete-family inference.

    \item An object-level analysis of representation complementarity using beyond-Raw, family-exclusive, and oracle recovery, together with controlled multi-exposure, prediction-fusion, and cross-detector comparisons.
\end{itemize}

The remainder of this paper is outlined as follows: Section \ref{related work} presents the various related works to low-light image enhancement and multi-view representation detection. In Section \ref{methodology}, we present details into our framework and approach to detector-aware downstream object detection. Section \ref{experiments} details the different implementations and evaluations. Finally in Section \ref{conclusion} we draw our conclusions and possible future works. 

\section{Related Work}
\label{related work}
\subsection{Task-Aware Low-Light Enhancement}
Several studies have addressed the enhancement of low-light images through Retinex-based decomposition \cite{Gasparyan2023, Li2024}, generative learning \cite{enlightengan}, Transformer-based restoration \cite{wang2023ultra,retinexformer} and zero-reference formulation \cite{zerodce, zerodce++, Mi2024}. Although these methods improve enhancement quality, many require paired training data or relatively complex architectures. Lightweight zero-reference methods instead learn enhancement directly from low-light images without paired well-exposed references. Zero-DCE estimates image-specific pixel-wise curves using a compact network \cite{zerodce}, while Zero-DCE++  reduces its computational cost \cite{zerodce++}. RUAS and SCI also pursue efficient reference-free enhancement through lightweight illumination modeling \cite{ruas, sci}, whereas Zero-DiDCE extends curve estimation to adaptively enhance, maintain, or suppress illumination \cite{Mi2024}. 

However, an enhancement that improves visual quality does not necessarily improve machine perception. Empirical evaluations have shown that LLIE methods can produce inconsistent or even harmful effects on classification and object detection despite improving perceptual quality \cite{wu2024}. This has motivated task-aware approaches that use semantic, detection, or foundation-model guidance to preserve information required by downstream vision: \cite{guoY2020} optimizes enhancement and object detection and selects an enhancement subnetwork according to the input. \cite{hashmi2023} uses task-related supervision to improve low-light hierarchical features, while \cite{Wang2025} explicitly models the relationship between enhancement and detector performance. More recent approaches use foundation models \cite{Gu_2025}, semantic priors \cite{Li_2026}, RAW metadata \cite{Shen2025}, or multiple enhancement experts \cite{amieod2026} to produce representations better suited to high-level vision.
These methods establish the value of task-aware enhancement by generally optimizing or selecting one task-oriented representation per input but give limited attention to whether multiple detector-aware representations of the same input provide complementary information for object detection.

\subsection{Pareto-Guided Multi-Representation Detection}
In multiobjective optimization (MOP), competing objectives are optimized separately rather than reduced into a single fixed weighted loss. \cite{Dsidri2012} and \cite{Sener2018} used the Multiple Gradient Descent Algorithm (MGDA) approach to obtain Pareto-critical solutions by finding a common descent direction across the objectives. \cite{Lin2019} applied Pareto Multi-Task Learning (Pareto MTL) to obtain several solutions from constrained subproblems associated with different trade-off regions, while \cite{navon2021} and \cite{Ruchte2021} learn preference-conditioned approximations of the Pareto front. \cite{Amakor2026} used an interactive preference-guided predictor–corrector method (Preference Pareto Exploration -- PPE) to navigate the solution set. Unlike methods intended to approximate the complete Pareto solutions, PPE can explore selected regions according to predefined or interactively revised preferences. When these different preference-directed solutions are applied to image enhancement, different enhancement models and multiple representations of the same input are produced.

This relationship between optimization trade-offs and image representations connects with low-light detection studies that use several enhanced versions of the same image. \cite{Dai2026} generated multiple exposure levels and combines them with the original image as detector inputs, while  \cite{amieod2026} uses several enhancement experts and selects an enhancement strategy according to the input. When multiple representations are processed independently, their predictions may contain overlapping detections of the same object as well as detections contributed by individual views. Non-Maximum Suppression (NMS) removes lower-confidence overlapping detections, while Soft-NMS reduces their confidence scores instead of removing them. Weighted Boxes Fusion (WBF) instead combines overlapping same-class boxes using their coordinates and confidence scores, providing a prediction-level mechanism for aggregating evidence across representations \cite{Bodla2017,Solovyev2021}.

\section{Methodology}
\label{methodology}
\begin{figure*}[t]
  \centering
  \includegraphics[width=0.8\textwidth]{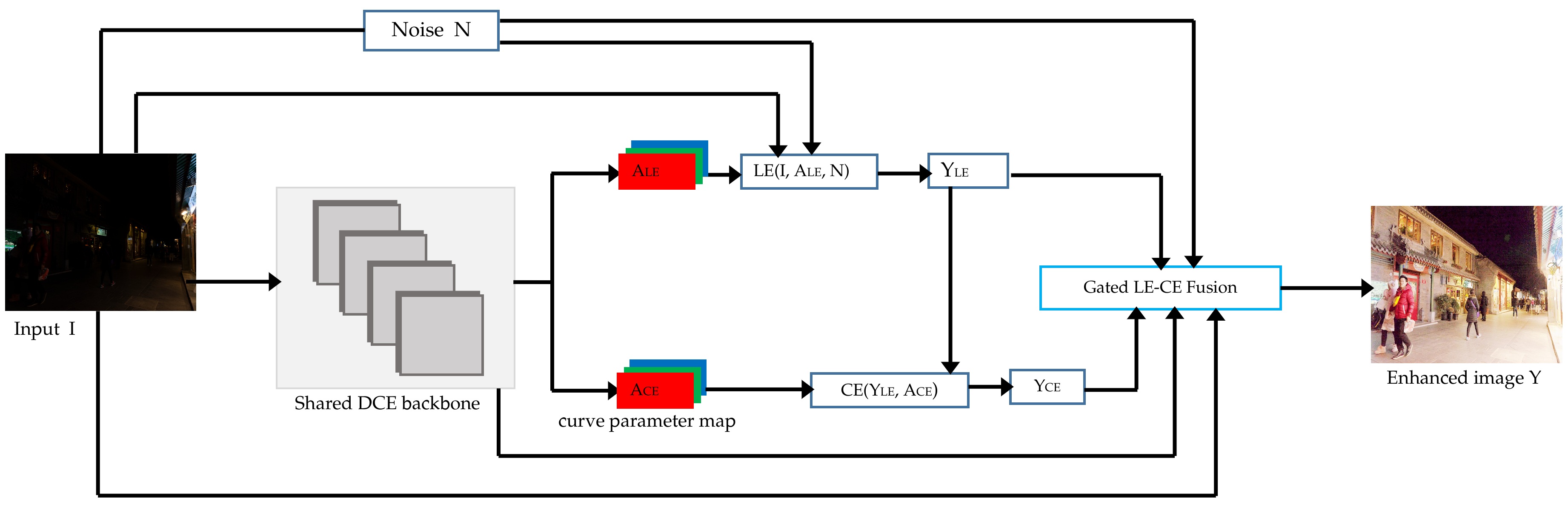}
  \caption{LE-CE network architecture}
  \label{fig:LE-CE}
\end{figure*}

Given a low-light RGB image $I$, our proposed framework generates multiple enhanced representations by exploring different preferences over five enhancement objectives and one detection objective. As illustrated in Fig.~\ref{fig:2}, the framework comprises three stages. First, the guidance detector $D_\phi$ is trained on the Raw low-light training images and annotations, after which its parameters $\phi$ are frozen. Second, the frozen detector provides task-level supervision while LE-CE is optimized using the five enhancement objectives and the detection objective. PPE explores this detector-aware multiobjective problem to obtain an initial Pareto-critical model and $M$ preference-directed models, which generate the representations $Y_0,\ldots,Y_M$. Third, for
downstream detection, each Raw or enhanced representation is treated as a separate view. The detector $D_\psi$ is trained according to the specified representation protocol and then applied independently to the corresponding Raw and enhanced test views. The resulting predictions are analyzed for complementary object recovery and combined using Weighted Boxes Fusion (WBF).

\subsection{LE-CE Enhancement Network}
Let $\mathcal E_\theta$ be the complete LE-CE network, where $\theta$ comprises its trainable parameters. Its input–output mapping is given as,
\begin{equation}
    Y = \mathcal{E}_\theta(I)
\end{equation}
with $I,Y\in[0,1]^{3\times h\times w}$ the input and enhanced images, respectively. In curve-based enhancement methods, such as the DCE-Net variants \cite{zerodce}, the network generates $Y$ through image-specific, spatially varying curve parameters rather than direct image reconstruction. For an intensity value $x\in[0,1]$ from any RGB channel, a single curve application is defined as 
\begin{equation}
    f_\alpha (x) = x + \alpha  x(1-x)
\end{equation}
where $\alpha$ controls the curve shape. DCE-Net generalizes $\alpha$ with eight pixel-wise RGB parameter maps predicted from the input by a curve-parameter network $g_\theta$:
\begin{equation}
A=g_\theta(I)=\{A_n\}_{n=1}^{8},\qquad A_n\in\mathbb R^{3\times h\times w}.\end{equation}
These maps are applied sequentially to the input image. Denoting the image after the $n$-th curve application by $I^{(n)}$, with $I^{(0)}=I$, the DCE-Net update is
\begin{equation}
\begin{gathered}
 I^{(n)}=I^{(n-1)}+A_n\odot I^{(n-1)}\odot\left(1-I^{(n-1)}\right), \\
 n=1,\ldots,8,   \end{gathered}\end{equation}
where $\odot$ is the element-wise multiplication. Collectively, the eight RGB maps form a 24-channel tensor $A\in\mathbb R^{24\times h\times w}$.

Extending this formulation, LE-CE uses a shared feature extractor with separate output heads for light enhancement (LE) and contrast enhancement (CE). The network predicts two 24-channel parameter tensors:
\begin{equation}(A_{\mathrm{LE}},A_{\mathrm{CE}})=g_\theta(I), \qquad A_{\mathrm{LE}},A_{\mathrm{CE}} \in\mathbb{R}^{24\times h\times w}.\end{equation}
The corresponding intermediate representations are
\begin{equation}Y_{\mathrm{LE}}=\operatorname{LE}(I,A_{\mathrm{LE}},N),\end{equation}
\begin{equation}Y_{\mathrm{CE}}=\operatorname{CE}(Y_{\mathrm{LE}},A_{\mathrm{CE}}).\end{equation}
$N$ is a noise-prior map estimated from $I$. As illustrated in Fig.~\ref{fig:LE-CE}, the gated LE-CE fusion module combines $Y_{\mathrm{LE}}$ and $Y_{\mathrm{CE}}$ to produce the enhanced output $Y$. We first define the noise prior and the spatial descriptor maps used by the fusion module.

The noise prior is obtained by normalizing each RGB channel $I_r$, $I_g$, and $I_b$ by the per-pixel channel mean and measuring the maximum absolute change over both spatial directions and all normalized channels, i.e.,
\[\mu=\frac{I_r+I_g+I_b}{3},\qquad Q_k=\frac{I_k}{\mu+\varepsilon},\quad k\in\{r,g,b\},\]
\begin{equation}\label{eq:N}
N=\operatorname{Norm}\left(\max_{k\in\{r,g,b\}}\left\{|\Delta_xQ_k|,|\Delta_yQ_k|\right\}\right),\end{equation}
where all channel operations are performed pixel-wise, $\Delta_x$ and $\Delta_y$ are the horizontal and vertical differences, and $\operatorname{Norm}(\cdot)$ is the per-image min–max normalization. The resulting deterministic map is used as a noise-sensitive variation prior rather than a direct noise measurement. 

The noise prior $N$ forms one of four single-channel descriptor maps used by the fusion gate. The remaining descriptors are the brightness map $B$, normalized local contrast $C$, and enhancement headroom map $H$:
\begin{equation}\label{eq:B}  B=0.299I_r+0.587I_g+0.114I_b\end{equation}
\begin{equation} \label{eq:C}C=\operatorname{Norm}\!\left(\sqrt{G(B^2)-G(B)^2+\varepsilon}\right),\end{equation}
\begin{equation} \label{eq:H}H=1-V_{\mathrm{LE}}, \end{equation}
where $G(\cdot)$ computes the local mean over a $5\times5$ pixel spatial window, with $\varepsilon$ ensuring numerical stability and $V_{\mathrm{LE}}=\max_{k\in\{r,g,b\}}Y_{\mathrm{LE}}^{k}$ the value component of $Y_{\mathrm{LE}}$. All four descriptors have the same spatial resolution as the input. The contrast map $C$ identifies locally structured regions, while $H$ measures the available intensity range before saturation.
Let $F\in\mathbb R^{64\times h\times w}$ be the feature tensor produced by the feature extractor shared by the LE and CE branches.
The fusion gate combines $F$ with the four descriptor maps to determine how much of the contrast-enhanced representation should be introduced at each pixel:
\begin{equation}
W_{\mathrm{CE}}=\sigma\!\left(\operatorname{Conv}_{1\times1}([F,B,C,N,H])\right)C(1-N)H.
\end{equation}
Here, $[\cdot]$ refers to channel-wise concatenation. Since $F$ has 64 channels and $B$, $C$, $N$, and $H$ are single-channel maps, their concatenation forms a 68-channel tensor, $[F,B,C,N,H]\in\mathbb{R}^{68\times h\times w}.$ The $1\times1$ convolution maps the 68-channel tensor to a single-channel spatial weight map, and the sigmoid function $\sigma(\cdot)$ bounds this learned response to $[0,1]$. The factor $C(1-N)H$ further suppresses the contribution of contrast enhancement in flat, noise-sensitive, and near-saturated regions.

The obtained weight $W_{\mathrm{CE}}$ controls the pixel-wise interpolation between the value components of the LE and CE representations:
\begin{equation}V_F=(1-W_{\mathrm{CE}})\odot V_{\mathrm{LE}}+W_{\mathrm{CE}}\odot V_{\mathrm{CE}}; \ \ \  V_{\mathrm{CE}}=\max_{k\in\{r,g,b\}}Y_{\mathrm{CE}}^k.\end{equation}
This implies that lower weights retain the value  $Y_{\mathrm{LE}}$, while higher weights introduce more contrast information from $Y_{\mathrm{CE}}$. Since $V_F$ is a single-channel map, it is applied to the RGB image $Y_{\mathrm{LE}}$ through pixel-wise rescaling:
\begin{equation}Y_F=\mathcal F_V(Y_{\mathrm{LE}},Y_{\mathrm{CE}},W_{\mathrm{CE}})=Y_{\mathrm{LE}}\odot\frac{V_F}{V_{\mathrm{LE}}+\varepsilon}.\end{equation}
The resulting single-channel spatial map is broadcast across the three RGB channels, allowing, $Y_F$ to adopt the fused value $V_F$ while preserving the RGB channel ratios of $Y_{\mathrm{LE}}$.

A final spatial blend retains the raw signal in bright regions and favours the fused enhancement in dark regions. From Eq. \eqref{eq:B}, the blending weight $\lambda$ is given by 
\begin{equation}\lambda=\sigma\!\left(30(B-0.5)\right),\end{equation}
\begin{equation}Y=\lambda \odot I+(1-\lambda)\odot Y_F,\end{equation}
where the sigmoid produces $\lambda\approx1$ for bright input pixels, thereby retaining the raw signal, and $\lambda\approx0$ for dark pixels, preserving the fused enhancement. The factor $30$ creates a sharp but differentiable transition around an input brightness of $0.5$.

\begin{figure*}[t]
  \centering
  \includegraphics[width=0.7\textwidth]{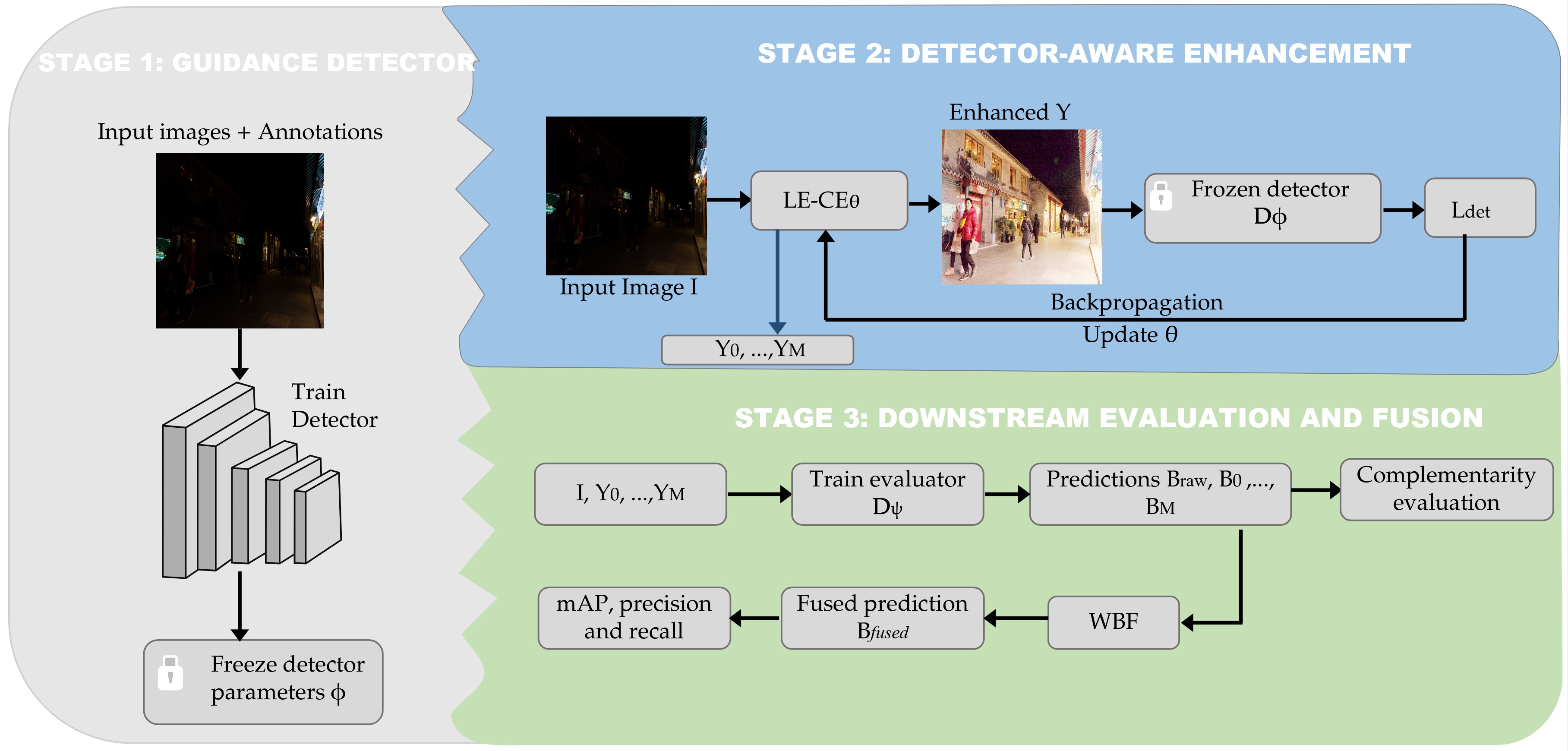}
  \caption{Overview of the proposed three-stage framework. Stage 1 trains the guidance detector $D_\phi$ on raw low-light images and freezes its parameters. Stage 2 uses the frozen detector to guide multiobjective LE-CE optimization and generate the initial and preference-directed Pareto representations $Y_0,\ldots,Y_M$. Stage 3 trains the downstream detector $D_\psi$, obtains predictions independently from the Raw and enhanced views, evaluates their object-level complementarity, and combines them using WBF.}
  \label{fig:2}
\end{figure*}

The LE-CE network serves as the enhancement backbone of our detector-aware multiobjective framework illustrated in Fig.~\ref{fig:2}. 

\subsection{Detector-aware multiobjective framework}
Training the LE-CE network requires balancing enhancement quality with the preservation of information relevant to object detection. These requirements may favour different image transformations and can therefore produce conflicting optimization directions. We consequently retain the enhancement and detection criteria as separate objectives rather than combining them through a fixed weighted sum.

\subsubsection{Enhancement and Detection Objectives}
The LE-CE network is trained without paired well-exposed reference images using four standard zero-reference loss functions, namely, illumination smoothness $\mathcal L_{\mathrm{tv}}$, spatial consistency $\mathcal L_{\mathrm{spa}}$, colour constancy $\mathcal L_{\mathrm{col}}$, and exposure control $\mathcal L_{\mathrm{exp}}$ \cite{zerodce}. Their definitions are provided in Appendix~\ref{app:enhancement_losses}. We additionally introduce two losses: 

A reliability-weighted contrast-structure loss $\mathcal L_{\mathrm{cs}}$ to regulate local contrast and preserve image boundaries while suppressing contributions from noisy regions 
\begin{equation}
\begin{gathered}
\mathcal L_{\mathrm{cs}}=\frac{1}{K}\sum_{i=1}^{K}w_i\left[\left|\gamma C_i(I)-C_i(Y)\right|+\lambda_c\left\|\nabla Y_i-\nabla I_i\right\|_1\right],\\[2pt]w_i=C_i(Y_{\mathrm{LE}})(1-N_i)H_i,
\end{gathered}
\label{eq:contrast_structure}
\end{equation}
where $i=1,\ldots,K$ indexes the local regions, $C_i(Y_{\mathrm{LE}})$ is the contrast operator in Eq. \eqref{eq:C} applied to $Y_{\mathrm{LE}}$, $N_i$ and $H_i$ are the noise-prior and headroom maps defined in Eqs. \eqref{eq:N} and \eqref{eq:H}, respectively. Each quantity is averaged over local region $i$. The factor $\gamma$ specifies the target contrast increase, while $\lambda_c>0$ balances contrast adjustment and boundary preservation. The reliability weight $w_i$ emphasizes structured regions with low estimated noise and sufficient enhancement headroom. It is detached from the computational graph during optimization to prevent trivial loss reduction through the weighting mechanism.

A detection loss $\mathcal L_{\mathrm{det}}$ computed from the predictions of a frozen guidance detector
\begin{equation} \mathcal L_\mathrm{det}(\theta; D_\phi) = \ell_D(D_\phi(Y_\theta),\mathcal{G}), \ \ \ \ \ \  \phi \ \text{fixed}. \end{equation}
$D_\phi$ is the guidance detector trained on the raw low-light training images, $\mathcal G$ is the ground-truth annotations, and $\ell_D$ is the detector’s native training loss. Gradients are backpropagated through $D_\phi$ to update only the LE-CE parameters $\theta$, encouraging $Y_\theta$ to retain detection-relevant information.

Together, these losses formulate LE-CE training as a six-objective optimization problem comprising five enhancement objectives and one detection objective. Because the raw objective values differ in numerical scale, we apply fixed positive scaling factors following the loss-balancing practice of \cite{zerodce}. For each objective, let
\begin{equation}L_j(\theta)=s_j\mathcal L_j(\theta),\qquad j=1,\ldots,6,\label{eq:scaled_objective}
\end{equation}
where $\mathcal L_j$ and $s_j>0$ are the corresponding unscaled loss and fixed scaling factor, respectively. The resulting objective vector is
\begin{equation}
    \mathbf L(\theta)=\left[L_{\mathrm{tv}},L_{\mathrm{spa}},L_{\mathrm{col}},L_{\mathrm{exp}},L_{\mathrm{cs}},L_{\mathrm{det}}\right]^\top.
    \label{eq:equation1}
\end{equation}
The scaling factors remain fixed across all datasets and training protocols. The corresponding multiobjective problem is expressed as
\begin{equation}
    \min_\theta \mathbf L(\theta)
\label{eq:mop}
\end{equation}
where $\theta$ denotes the LE-CE parameters.
\begin{definition}
A solution $\theta^\star$ is Pareto optimal if there does not exist $\theta$ such that
\begin{equation}  L_i(\theta)\leq  L_i(\theta^\star) \quad\forall i,\end{equation}
\begin{equation} L_j(\theta) < L_j(\theta^\star)\quad\text{for at least one }j.
\end{equation}
The collection of Pareto-optimal parameters forms the Pareto set $\mathcal P = \left\{ \theta:\nexists\,\theta^\star\text{ that dominates }\theta\right\},$ while its image in objective space, $\mathcal F=\left\{\mathbf L(\theta):\theta\in\mathcal P\right\},$ forms the Pareto front.
\end{definition}

\begin{definition}
For differentiable objectives, a solution $\theta^\star$ is Pareto critical if there exist $\alpha_j\geq0$ with $\sum_{j=1}^{6}\alpha_j=1$ satisfying 
\begin{align}
\sum_{j=1}^{6}\alpha_j\nabla_\theta L_j(\theta^\star)=0.
\label{eq:kkt}
\end{align}
\end{definition}

Eq.~\eqref{eq:kkt} indicates that no common local descent direction improves all six objectives. 

\subsubsection{Preference-Guided Pareto Exploration}
\label{ppe}

To obtain multiple solutions to the detector-aware multiobjective problem in Eq. \eqref{eq:mop}, we employ PPE. In PPE, a preference vector
\begin{equation}
 \mathbf r=[r_1,\ldots,r_6]^\top,
\qquad r_j\in[-1,1], \ \ \ j= 1, \cdots, 6
\end{equation}
specifies the desired local change in each objective. A negative value requests a decrease in the corresponding loss, a positive value permits an increase, and zero imposes no directional preference. The magnitude indicates the relative strength of the preference. 

PPE first applies multiple gradient descent (MGDA) to obtain an initial Pareto-critical enhancement model $\theta_0^\star$. Given a preference vector $\mathbf r$, the predictor takes a step from the current Pareto-critical model $\theta^\star$:
\begin{equation}\theta_{\mathrm{pred}}=\theta^\star+\eta\nu_{\mathbf r},\end{equation}
where $\eta>0$ is the step size and $\nu_{\mathbf r}$ is the preference-directed tangent direction. This direction follows the requested objective changes while remaining tangent to the local Pareto-critical set. Because $\theta_{\mathrm{pred}}$ may no longer satisfy the Pareto-criticality condition, MGDA is applied as the corrector to obtain a nearby corrected model. 
This predictor--corrector continuation is advantageous when generating multiple trade-off solutions. Unlike fixed scalarization, which requires an independent optimization for each loss-weight configuration, PPE computes the initial model once and obtains additional solutions through local predictor–corrector continuation, thereby significantly reducing the training cost of each additional solution while allowing for user-specified steering \cite{Amakor2026}.

To generate our representation set, we use $r_j\in\{-1,0\}$, as all six objectives are minimized. A value $-1$ selects an objective for prioritized reduction, whereas objectives assigned $0$ remain active without an explicit directional request. These entries are directional preferences rather than scalar loss weights. Assigning the same nonzero magnitude ensures that the preference vectors differ only in the selected objective combinations, without introducing preference strength as an additional design variable.
Let
\begin{equation} \mathcal R = \left\{\mathbf r^{(1)},\ldots,\mathbf r^{(M)}\right\},\qquad M=4,\end{equation}
be the predefined preference set, where $m\in\{1,\ldots,M\}$ indexes the preferences and their corresponding models. Following the objective ordering in Eq. \eqref{eq:equation1}, four preferences are specified:
\begin{equation}\label{eq:pweights}
\begin{aligned}
\mathbf r^{(1)}&=[0,-1,0,-1,0,-1],\\
\mathbf r^{(2)}&=[-1,0,-1,0,0,-1],\\
\mathbf r^{(3)}&=[0,0,0,0,-1,-1],\\
\mathbf r^{(4)}&=[-1,-1,0,0,0,-1].
\end{aligned}
\end{equation}
The detection objective is prioritized in every vector, while the enhancement objectives are varied to generate distinct behaviors. Specifically, $\mathbf r^{(1)}$ targets spatial consistency and exposure, $\mathbf r^{(2)}$ curve smoothness and colour consistency, $\mathbf r^{(3)}$ contrast–structure, and $\mathbf r^{(4)}$ curve smoothness and spatial consistency. Collectively, the four vectors prioritize every enhancement objective at least once while keeping the representation set compact. A vector assigning $-1$ to all six objectives is not included because simultaneous reduction of every objective does not define a targeted trade-off direction for generating diversity. The predefined preference set $\mathcal R$ is not intended to exhaust the admissible PPE preference space or constitute an optimal set. For each $\mathbf r^{(m)}\in\mathcal R$, the corresponding enhancement parameters are
\begin{equation}\theta_m^\star=\operatorname{PPE}\left(\theta_0^\star,\mathbf L,\mathbf r^{(m)}\right), \qquad m=1,\ldots,M. \label{eq:ppe_models}\end{equation}
PPE obtains the initial Pareto-critical model once and uses it to initialize the preference-directed predictor–corrector continuations. The computational cost therefore consists of one initial MGDA optimization and four local continuation runs from $\theta_0$ to $\theta_m$, rather than five independent training runs from random initialization.
Applying the initial and preference-directed models to the same low-light image gives
\begin{equation} Y_0=\mathcal E_{\theta_0^\star}(I),\qquad Y_m=\mathcal E_{\theta_m^\star}(I),\quad m=1,\ldots,M. \label{eq:pareto_representations}\end{equation}
The set $\{Y_m\}_{m=0}^{M}$ contains the initial representation $Y_0$ and four preference-directed representations. The index $m=0$ refers to the initial Pareto-critical model and has no associated preference vector. 

\subsection{Multi-Representation Prediction Fusion}
To evaluate these representations for downstream object detection, a detector $D_\psi$ is trained for each evaluation setting using its designated combination of Raw and enhanced training representations. The exact image combinations are specified in the experimental protocol. The trained detector is then applied independently to the corresponding Raw and Pareto-enhanced test views:
\begin{equation}\hat{\mathcal B}_{\mathrm{raw}}=D_\psi(I),\qquad\hat{\mathcal B}_{m}=D_\psi(Y_m),\quad m=0,\ldots,M, \label{eq:view_predictions}\end{equation}
where $\hat{\mathcal B}_{\mathrm{raw}}$ and $\hat{\mathcal B}_m$ contain the predicted bounding boxes, class labels, and confidence scores from the raw and enhanced views, respectively. Processing the views independently allows their detections to be analyzed for complementary object recovery before fusion.
The predictions are combined using WBF:
\begin{equation}\hat{\mathcal B}_{\mathrm{fused}}=\operatorname{WBF}\left(\hat{\mathcal B}_{\mathrm{raw}},\hat{\mathcal B}_0,\ldots,\hat{\mathcal B}_M\right). \label{eq:all_view_wbf}\end{equation}
WBF groups overlapping same-class detections and combines their coordinates according to their confidence scores, allowing evidence from multiple representations to contribute to the final prediction. The fused output is used to determine whether complementary detections available across the Raw and Pareto-enhanced views translate into improved downstream detection.

\subsection{Dataset-Adaptive Validation-Guided Pareto Representation Selection}
\label{validation-guided-pareto}
The fusion in \eqref{eq:all_view_wbf} uses the complete representation set $\{Y_m\}_{m=0}^{M}$. However, the contribution of individual representations may vary across datasets, and processing every view increases full-data generation and inference costs. We therefore introduce an optional validation-guided procedure for selecting a compact, dataset-specific subset. Because each preference-directed representation $Y_m$, $m\geq1$, is associated with $\mathbf r^{(m)}$ through Eqs. \eqref{eq:ppe_models} and \eqref{eq:pareto_representations}, the selected representations also indicate which predefined preferences are useful for the dataset.

Let $\mathcal M=\{0,\ldots,M\}$ index the candidate representations, where $m=0$ is the initial Pareto-critical representation and $m\geq1$ a preference-directed representation. All corresponding enhancement models are trained using only the training split and fixed before validation screening. For each validation image \(I_i^{\mathrm{val}}\), every candidate representation is generated as
\begin{equation}
Y_{i,m}^{\mathrm{val}}
=
\mathcal E_{\theta_m^\star}(I_i^{\mathrm{val}}),
\qquad m\in\mathcal M.    
\end{equation}
\begin{algorithm}[t]
\caption{Validation-Guided Pareto Representation Selection}
\label{alg:representation_selection}
\begin{algorithmic}[1]
\Require Validation image--annotation pairs $\mathcal D_{\mathrm{val}}=\{(I_i^{\mathrm{val}},\mathcal G_i^{\mathrm{val}})\}_{i=1}^{n_{\mathrm{val}}}$, candidate models $\{\theta_m^\star\}_{m\in\mathcal M}$, frozen Raw-trained detector $D_\phi$, Representation budget $b_{\max}$, tolerance $\varepsilon$, fixed WBF settings.
\Ensure Selected indices $S^\star$, models $\Theta^\star$,
and associated preferences $\mathcal R^\star$

\State Run $D_\phi$ on all Raw validation images
\State Store the Raw predictions

\For{each $m\in\mathcal M$}
    \State Generate
    $Y_{i,m}^{\mathrm{val}}
    =\mathcal E_{\theta_m^\star}(I_i^{\mathrm{val}})$
    for all validation images
    \State Run $D_\phi$ on $\{Y_{i,m}^{\mathrm{val}}\}_i$
    \State Store the resulting predictions
\EndFor

\State Record Raw-only performance as a reference

\For{each $\varnothing\neq S\subseteq\mathcal M$
       with $|S|\leq b_{\max}$}
    \State Fuse the stored predictions from Raw and $S$
    using \Statex \hspace{2mm}WBF
    \State Compute validation $\operatorname{mAP}_{50}$
    and false positives
    \State Store the resulting score $q(S)$
\EndFor

\State $q^\star \gets
\max_{\substack{
\scriptsize{\varnothing\neq S\subseteq\mathcal M}\\
\scriptsize{|S|\leq b_{\max}}
}}q(S)$

\State $\mathcal S_\varepsilon \gets
\{S:q(S)\geq q^\star-\varepsilon\}$

\State Select $S^\star\in\mathcal S_\varepsilon$ by:
\Statex \hspace{\algorithmicindent}
(1) fewest enhanced representations;
\Statex \hspace{\algorithmicindent}
(2) highest validation $\operatorname{mAP}_{50}$;
\Statex \hspace{\algorithmicindent}
(3) fewest false positives

\State $\Theta^\star\gets
\{\theta_m^\star:m\in S^\star\}$

\State $\mathcal R^\star\gets
\{\mathbf r^{(m)}:m\in S^\star,\;m\geq1\}$

\State \Return $S^\star$, $\Theta^\star$, and
$\mathcal R^\star$
\end{algorithmic}
\end{algorithm}
The frozen raw-trained detector \(D_\phi\) then produces
\begin{equation}\hat{\mathcal B}_{i,\mathrm{raw}}^{\mathrm{val}} =D_\phi(I_i^{\mathrm{val}}),
\qquad
\hat{\mathcal B}_{i,m}^{\mathrm{val}}=D_\phi(Y_{i,m}^{\mathrm{val}}),
\quad m\in\mathcal M.\end{equation}
These predictions are computed once and stored for reuse across all subset evaluations. Candidate subsets are then formed from the index set \(\mathcal M\). A subset \(S\subseteq\mathcal M\) specifies which enhanced representations are fused with Raw. For example, \(S=\{0,3\}\) includes \(Y_0\) and \(Y_3\). Raw is always included separately and is therefore not an element of \(S\). Every nonempty subset satisfying \(|S|\leq b_{\max}\) is evaluated, where \(b_{\max}\) is the maximum number of enhanced representations that may be retained. For validation image \(i\), the corresponding fused prediction is
\begin{equation}
\hat{\mathcal B}_{i}^{\mathrm{val}}(S)= \operatorname{WBF} \left( \hat{\mathcal B}_{i,\mathrm{raw}}^{\mathrm{val}}, \{\hat{\mathcal B}_{i,m}^{\mathrm{val}}:m\in S\}\right).
\end{equation}
Candidate subsets are ranked by validation mAP$_{50}$, which measures average precision at an IoU threshold of $0.50$. This criterion measures the downstream detection performance obtained by fusing Raw with the representations indexed by \(S\). The score is
\begin{equation}
q(S)=\operatorname{mAP}_{50}\left(\left\{\hat{\mathcal B}_{i}^{\mathrm{val}}(S)\right\}_{i=1}^{n_{\mathrm{val}}},\left\{\mathcal G_i^{\mathrm{val}}
\right\}_{i=1}^{n_{\mathrm{val}}}\right),
\label{eq:subset_score}
\end{equation}
where $n_{\mathrm{val}}$ is the number of validation images, $\mathcal G_i^{\mathrm{val}}$ the ground-truth annotations for image $i$. The best score under the representation budget is
\begin{equation}q^\star=\max_{\substack{\varnothing\neq S\subseteq\mathcal M\\|S|\leq b_{\max}}}q(S).\label{eq:best_subset_score}\end{equation}
We then select the smallest subset whose score is within $\varepsilon$ of $q^\star$:
\begin{equation}S^\star \in \operatorname*{arg\,min}_{\substack{\varnothing\neq S\subseteq\mathcal M,\;|S|\leq b_{\max}\\q(S)\geq q^\star-\varepsilon}}|S|.\label{eq:selected_subset}
\end{equation}
Here, $\varepsilon$ is the maximum accepted reduction in validation mAP$_{50}$ relative to the best observed score. If multiple subsets have the same minimum size, ties are resolved by higher validation mAP\(_{50}\), followed by fewer false positives, as summarized in Algorithm~\ref{alg:representation_selection}. Once selected, only the enhancement models indexed by \(S^\star\), and their associated preference vectors where \(m\geq1\), are retained for downstream evaluation. A downstream detector $D_\psi$ is then trained using Raw and the selected representations. The selected subset and predetermined WBF configuration are fixed for test evaluation.

This procedure selects only among the supplied candidates and does not search the full PPE preference space; its recommendation is therefore dataset-specific and conditional on the candidate set. Although validation representations is to be generated for every candidate model during screening, only the selected models are subsequently used to generate representations for downstream detector training and test-time inference.

\section{Experiments}
\label{experiments}

We conducted image-quality assessment, Pareto-representation complementarity, downstream object-detection, prediction-fusion, cross-detector transfer and  architectural-ablation experiments to evaluate our proposed detector-aware LE-CE framework. Details of the LE-CE and detector implementation configurations are shown in Appendix \ref{archi} and \ref{det_config}.

\subsection{Experimental setup}
We conducted our experiments on datasets containing exclusively low-light images with corresponding object detection annotations. This avoids reliance on paired well-exposed reference images or mixed-exposure datasets. These datasets include ExDark dataset consisting of $7,363$ low-light images \cite{Exdark}, DarkFace dataset with $6,000$ real world nighttime low-light images \cite{darkface} and Low-Light Visible-Infrared Paired (LLVIP) dataset with $15,488$ visible dark scene images \cite{llvip}. 
More detailed breakdown of the train-validation-test split are included in Appendix Table \ref{data-table}. 

As shown in Fig.~\ref{fig:2}, to enable our preference Pareto enhancement to be detector aware, we first fine-tuned the guidance detector $D_\phi$  using the COCO-pretrained Ultralytics YOLO11n model\cite{yolo11_ultra} on the raw training images and their annotations at an input resolution of $640\times640$ for each dataset, after which the resulting parameters $\phi$ are frozen. During LE-CE optimization, each raw image $I$ is resized to $256\times256$ and enhanced to produce $Y$, which is then passed through the frozen detector $D_\phi$ to compute $\mathcal L_\mathrm{det}$. The $256\times256$ enhancement resolution provides a fixed size for batching of images with different native dimensions while controlling the memory and computational cost of backpropagating through the frozen detector. Because YOLO11n is fully convolutional, $\mathcal L_{\mathrm{det}}$ remains differentiable with respect to the enhanced image at this resolution. 

For all training, the objective-scaling factors defined in Eq. \eqref{eq:scaled_objective} were fixed across all datasets as $(s_{\mathrm{tv}},s_{\mathrm{spa}},s_{\mathrm{col}}, s_{\mathrm{exp}},s_{\mathrm{cs}},s_{\mathrm{det}}) = (200,10,5,10,5,1)$ and $\gamma=1.02$ and $\lambda_c=0.8$ for $\mathcal L_{\mathrm{cs}}$ in Eq. \eqref{eq:contrast_structure}. The objectives in Eq. \eqref{eq:mop} are optimized jointly, with gradients from $L_{\mathrm{det}}$ backpropagated through the frozen detector to update only the enhancement parameters $\theta$.
Using PPE with settings detailed in Appendix \ref{ppeset}, we first obtained the initial Pareto-critical solution and then use the four predefined preferences from Eq. \eqref{eq:pweights} to generate four additional solutions. The detection objective is included in every preference to keep the generated enhancements detector-aware, while the enhancement objectives are varied to produce different trade-offs. For each preference, the predictor moves toward the requested trade-off and the corrector returns the solution toward Pareto criticality. This produces the initial representation $Y_0$ and four preference-directed representations $Y_1,\ldots,Y_4$. For comparison, we use a matched multi-exposure baseline in which representation diversity is produced by varying the target value of $L_{\mathrm{exp}}$ \cite{Dai2026}. The same scaled loss components are retained but combined into the scalar objective $\sum_{j=1}^{6}L_j(\theta),$ without PPE. Five representations are generated using target exposure values $E=\{0.35,0.45,0.50,0.60,0.65\}$, which control the desired average intensity of the enhanced regions. The baseline uses the same LE-CE architecture, detector guidance, training data, and number of representations as the Pareto family, thereby isolating preference-directed objective variation from exposure-only variation.

\begin{figure*}[t]
  \centering
  \includegraphics[width=1\textwidth]{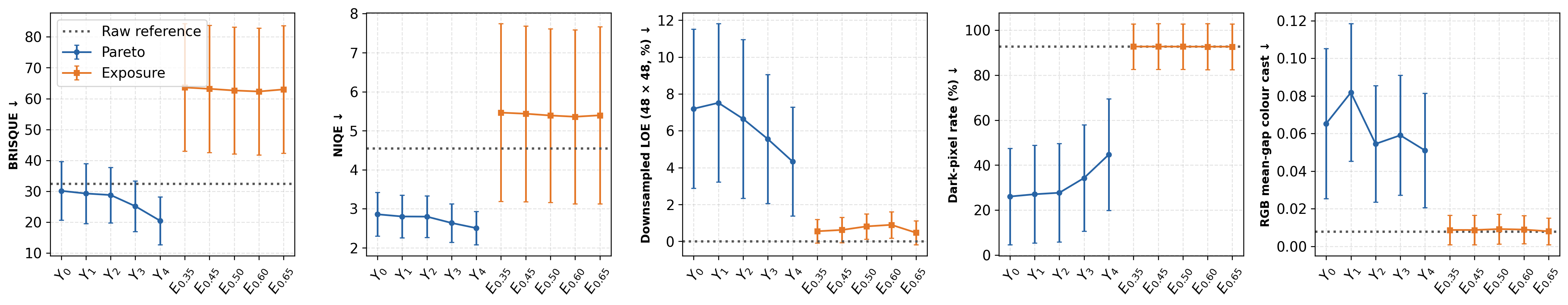}
  \caption{Image-quality characteristics of the Pareto and Exposure representations on DarkFace dataset.  From left to right, the panels show BRISQUE, NIQE, downsampled LOE ($48\times48$), dark-pixel percentage, and RGB mean gap. Blue circles are the Pareto representations $Y_0$--$Y_4$, and orange squares are the exposure representations generated from the different targets in the set $E$. Each circle or square shows the mean across images, and its vertical error bar shows the corresponding standard deviation. The dotted horizontal line in each panel indicates the mean value for the Raw images.
  }
  \label{fig:3}
\end{figure*}
We next evaluate the Pareto and exposure-based representations for downstream object detection using separately fine-tuned evaluation detectors $D_\psi$, instantiated as YOLO11n and RT-DETR-L \cite{detr}. For each dataset and detector architecture, $D_\psi$  is trained and evaluated at an input resolution of $640\times640$ under four protocols: Raw-only, Raw+Pareto, Raw+Exposure, and shared Raw+Pareto+Exposure. Each protocol is repeated with three detector-training seeds $\{0,1,2\}$, and results are reported as the mean and standard deviation over these three seeded runs. 
In the Raw+Pareto and Raw+Exposure training, we used balanced representation scheduling to avoid increasing the contribution of an image merely because multiple representations are available. Each training image contributes one representation per epoch and cycles once through its raw representation and five enhanced representation over six epochs. The ordering is determined by the detector-training seed. For shared Raw+Pareto+Exposure training, we used balanced-family sampling, assigning approximately one-third of the samples in each epoch to Raw, Pareto, and Exposure. The five representation within each enhanced family are sampled as evenly as possible, while each underlying image remained limited to one representation per epoch. This provides comparable exposure to the two enhancement families under identical detector weights.
All representations inherits the annotations of their corresponding Raw images. The predefined training, validation, and test splits were retained throughout. Additional scheduling details are provided in Appendix \ref{scheduling}.

We analyzed predictions from the Raw and enhanced representations to quantify complementary object recovery. Here, we used shared Raw+Pareto+Exposure detector so that all predictions are produced using identical detector weights. The complete Pareto and Exposure representation sets were compared by identifying the ground-truth objects recovered by Raw, each enhanced family, or both. Predictions with confidence \(\geq0.25\) were processed in descending confidence order and matched class-wise to previously unmatched ground-truth objects at IoU \(\geq0.50\), ensuring that no ground-truth object is counted as recovered more than once.
Sensitivity to the confidence threshold was additionally evaluated at \(0.10\), \(0.25\), \(0.40\), and \(0.50\), while the recovery-matching IoU threshold remained fixed at \(0.50\).

For prediction fusion, we evaluated both method-specific and shared-detector protocols. Under the method-specific protocols, predictions from the Raw+Pareto detector were fused over the complete Raw+Pareto set, while predictions from the Raw+Exposure detector were fused over the complete Raw+Exposure set. The Raw-only detector provided the non-fused baseline. Under the shared-detector protocol, predictions were fused separately over the Raw+Pareto and Raw+Exposure sets to compare both families using identical detector weights. All fusion configurations used class-wise WBF with equal representation weights, a candidate-score threshold of \(0.001\), and a box-matching IoU threshold of \(0.55\). No learned confidence calibration or per-representation score normalization was applied.

As an auxiliary efficiency analysis, we applied the validation-guided procedure in Section \ref{validation-guided-pareto} to identify compact dataset-specific Pareto subsets without the need to process the complete representation family. Selection used only the validation set and the WBF configuration defined above. Candidate subsets were ranked by validation $\mathrm{mAP}_{50}$, and the smallest subset within the specified tolerance of the best validation score is selected. This analysis provides candidate low-cost fusion configurations.

Fusion performance was evaluated using precision, recall, mAP\(_{50}\), and mAP\(_{50:95}\), with the latter averaged over IoU thresholds from \(0.50\) to \(0.95\) in increments of \(0.05\). NMS and Soft-NMS were additionally evaluated on the validation sets to assess sensitivity to the fusion method, while sensitivity to the WBF candidate-score and box-matching thresholds is reported in Appendix Fig.~\ref{fig:wbf_sensitivity}.

All experiments were carried out on the DGX-A100 compute cluster that consists of a total of 64 A100  NVidia GPUs, installed in 12 interconnected nodes with each node having two 64 Core (physical) AMD Rome CPUs installed, where only 1 GPU was allocated for this work using Python 3.11.5. The source code is available at \url{https://github.com/aamakor/MOP-zeroLECE}.

\begin{table*}[t]
\centering
\caption{Object-level complementarity under the shared YOLO11n detector. Exclusive recovery is the percentage of annotated
objects recovered by one enhanced family but by neither Raw nor the other enhanced family. Beyond-Raw recovery is the percentage recovered by the enhanced family but not by Raw. Oracle coverage is the percentage recovered by Raw or by the enhanced family. All predictions are generated using the same shared-detector weights. Results are presented as mean $\pm$ standard deviation over three detector seeds, with bold indicating the higher value between Pareto and Exposure for each dataset and measure.}
\label{tab:shared_complementarity}
\small
\begin{tabular}{lcccccc}
\toprule
& \multicolumn{2}{c}{Exclusive recovery (\%)}
& \multicolumn{2}{c}{Beyond-Raw recovery (\%)}
& \multicolumn{2}{c}{Oracle coverage (\%)} \\
\cmidrule(lr){2-3}
\cmidrule(lr){4-5}
\cmidrule(lr){6-7}
Dataset
& Pareto & Exposure
& Pareto & Exposure
& Pareto & Exposure \\
\midrule
ExDark
& $\mathbf{3.529 \pm 0.125}$
& $1.596 \pm 0.065$
& $\mathbf{6.051 \pm 0.278}$
& $4.117 \pm 0.169$
& $\mathbf{73.176 \pm 0.587}$
& $71.243 \pm 0.508$ \\

DarkFace
& $\mathbf{5.640 \pm 0.180}$
& $1.647 \pm 0.176$
& $\mathbf{7.349 \pm 0.195}$
& $3.357 \pm 0.142$
& $\mathbf{48.748 \pm 0.512}$
& $44.755 \pm 0.680$ \\

LLVIP
& $\mathbf{1.281 \pm 0.294}$
& $1.068 \pm 0.109$
& $\mathbf{2.923 \pm 0.236}$
& $2.710 \pm 0.137$
& $\mathbf{88.766 \pm 0.560}$
& $88.553 \pm 0.923$ \\
\bottomrule
\end{tabular}
\end{table*}

\begin{figure*}[t]
  \centering
  \includegraphics[width=0.7\textwidth]{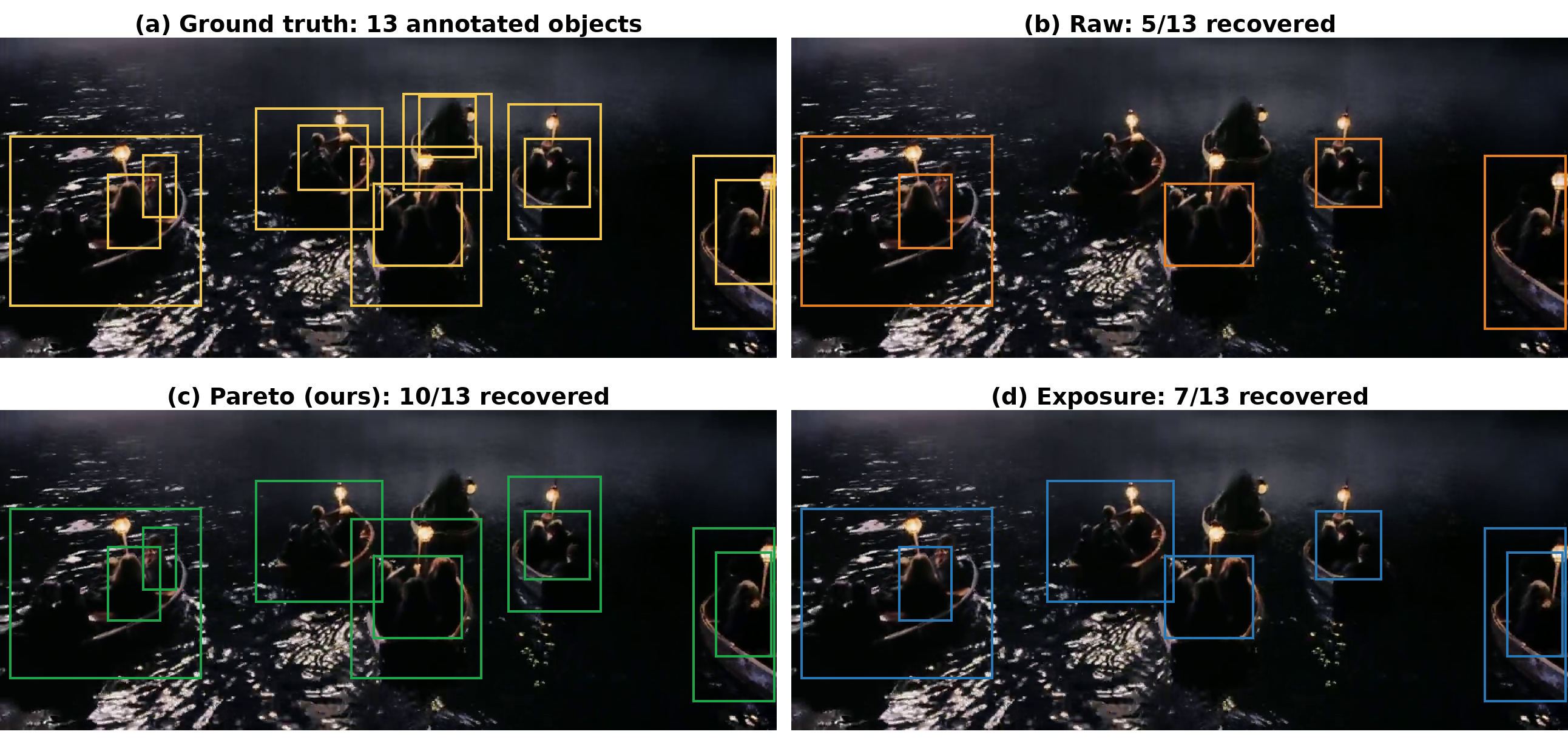}
  \caption{Illustrative object-recovery example on ExDark dataset image. The image contains $13$ annotated objects (a). Under the shared Raw+Pareto+Exposure detector, Raw recovered $5$ objects (b), the Pareto family recovered $10$ objects (c), and the Exposure family recovered $7$ objects (d).}
  \label{fig:obj}
\end{figure*}

\subsection{Image-quality evaluation}

We characterize the visibility--quality variation among $Y_0$--$Y_4$ rather than seek a single optimal enhancement. The Pareto and Exposure representations are compared using BRISQUE \cite{bisque} and NIQE \cite{niqe} for no-reference perceptual
quality, dark-pixel percentage for remaining underexposure, RGB mean gap for global colour imbalance, and lightness-order error (LOE) \cite{loe} for distortion of relative lightness ordering. To make the pairwise lightness-order computationally tractable and evaluation consistent across images of different resolutions, both Raw and enhanced images were resized to $48\times48$ before computing LOE offline. The same procedure was applied to every representation and comparison method. 

Lower BRISQUE and NIQE indicate better predicted perceptual quality, lower LOE indicates greater preservation of the Raw image's lightness ordering, and lower RGB mean gap indicates less global colour imbalance. A lower dark-pixel percentage indicates fewer pixels remaining below the low-intensity threshold, but does not alone establish better overall quality.

Fig.~\ref{fig:3} presents the DarkFace results. Across $Y_0$--$Y_4$, BRISQUE, NIQE, and LOE generally decrease, while the dark-pixel percentage increases. RGB mean gap also varies, with $Y_1$ showing the largest value. These changes reveal a trade-off between perceptual and lightness-order measures and the proportion of pixels remaining below the low-intensity threshold. By comparison, the Exposure representations obtain lower LOE and RGB mean-gap values but retain a much larger proportion of dark pixels. Across the five exposure targets, we observe most metrics remain relatively stable or change gradually in one direction, consistent with varying a single exposure-control parameter. Overall, the different objective preferences of $Y_0$--$Y_4$ produce metric-dependent image-quality profiles  that are not reproduced by varying the exposure target alone.

Results for ExDark and LLVIP are provided in Appendix Fig.~\ref{fig:image_quality_appendix}, which further shows that Exposure family generally follows stable or monotonic trends as its target increases while the Pareto representations instead exhibit dataset- and metric-dependent profiles for the different preferences. Complete numerical results and comparisons with Zero-DCE \cite{zerodce}, Zero-DCE++ \cite{zerodce++}, EnlightenGAN \cite{enlightengan}, and Retinexformer \cite{retinexformer}, are reported in Appendix Table~\ref{tab:image_quality}. Additional diagnostics such as the Mean luminance, saturated-pixel
percentage, and dark-region residual variation, and the metric definitions are provided in Appendix Table~\ref{tab:appendix_diagnostics} and Appendix \ref{metrics} respectively.

These image-quality differences do not establish whether the representations recover complementary objects. Section \ref{pareto} therefore examines object-level recovery.

\subsection{Pareto-representation complementarity}
\label{pareto}

We assess object-level complementarity using predictions generated by the shared Raw+Pareto+Exposure detector and the object-recovery procedure defined in the Experimental Setup. Let $\mathcal G_R$, $\mathcal G_P$, and $\mathcal G_E$ denote the ground-truth objects recovered from the Raw, Pareto, and Exposure representations respectively, where
\begin{equation}
\mathcal G_P=\bigcup_{m=0}^{4}\mathcal G_{Y_m}, \qquad \mathcal G_E=\bigcup_{q=1}^{5} \mathcal G_{E_q}.
\label{eq:family_recovery_sets}
\end{equation}
For each enhanced family $Z\in\{P,E\}$, we measure 
\[B_Z=\frac{|\mathcal G_Z\setminus\mathcal G_R|}{|\mathcal G|},\qquad X_Z=\frac{|\mathcal G_Z\setminus(\mathcal G_R\cup\mathcal G_{\bar Z})|}{|\mathcal G|},\]
\[ O_Z=\frac{|\mathcal G_R\cup\mathcal G_Z|}{|\mathcal G|},\]
where $B_Z$, $X_Z$, and $O_Z$ are the beyond-Raw recovery, family-exclusive recovery, and oracle coverage, respectively. Here, $\bar Z$ is the alternative enhanced family, such that $\bar P=E$ and $\bar E= P$. In Table~\ref{tab:shared_complementarity} we report 
the family-level results obtained using the shared detector. Pareto achieves numerically higher beyond-Raw recovery on ExDark, DarkFace, and LLVIP, reaching $6.05\%$, $7.35\%$, and $2.92\%$, respectively, compared with $4.12\%$, $3.36\%$, and $2.71\%$ for Exposure. Pareto also obtains higher family-exclusive recovery and oracle coverage across all three datasets, with smaller margins on LLVIP. Fig.~\ref{fig:obj} shows an instance of such recovery from an image in the Exdark dataset. These shows that the Pareto family recovers more objects beyond those recovered from Raw and includes objects not recovered by either Raw or the Exposure family.

To examine how this family-level complementarity is distributed among the individual representations, we also show the view-level results in Appendix Tables \ref{tab:view_diversity_exdark}--\ref{tab:view_diversity_llvip}. Among $Y_0$--$Y_4$, $Y_1$ contributes the most view-exclusive recoveries on ExDark and LLVIP, whereas $Y_4$ contributes the most on DarkFace. No single Pareto-enhanced view therefore dominates across all datasets. This dataset-dependent distribution supports retaining multiple objective trade-offs rather than selecting one fixed representation a priori.

\subsection{Downstream detection and fusion}
\begin{table*}[t]
\centering
\caption{WBF diagnostics for the method-specific Pareto and Exposure detectors. Retention is the proportion of ground-truth objects recovered exclusively by enhanced views before fusion that remain recovered after WBF. Precision, recall, and false positives (FP) per image are computed at a confidence threshold of $0.25$ using class-wise one-to-one matching at $\operatorname{IoU}\geq0.50$. Results are reported as mean $\pm$ standard deviation over three seeds.}
\label{tab:wbf_diagnostics}
\setlength{\tabcolsep}{8pt}
\renewcommand{\arraystretch}{1.10}
\begin{tabular}{llcccc}
\toprule
Dataset & Views & Retention (\%) & Precision & Recall & FP/image \\
\midrule
\multirow{2}{*}{ExDark}
 & Pareto   & $91.17 \pm 1.06$ & $0.597 \pm 0.006$
            & $0.714 \pm 0.002$ & $1.450 \pm 0.035$ \\
 & Exposure & $86.17 \pm 1.21$ & $0.618 \pm 0.002$
            & $0.701 \pm 0.004$ & $1.304 \pm 0.016$ \\
\midrule
\multirow{2}{*}{DarkFace}
 & Pareto   & $89.02 \pm 1.11$ & $0.599 \pm 0.003$
            & $0.474 \pm 0.004$ & $2.659 \pm 0.041$ \\
 & Exposure & $82.50 \pm 2.75$ & $0.640 \pm 0.011$
            & $0.443 \pm 0.005$ & $2.086 \pm 0.123$ \\
\midrule
\multirow{2}{*}{LLVIP}
 & Pareto   & $83.11 \pm 2.22$ & $0.652 \pm 0.031$
            & $0.893 \pm 0.005$ & $1.147 \pm 0.162$ \\
 & Exposure & $74.68 \pm 0.84$ & $0.756 \pm 0.018$
            & $0.874 \pm 0.003$ & $0.676 \pm 0.066$ \\
\bottomrule
\end{tabular}
\end{table*}
\begin{table}[t]
\centering
\caption{Comparison of prediction-fusion methods on the validation
sets. Results are averaged over three seeds and across the Pareto
and Exposure representation families.}
\label{tab:fusion_ablation}
\small
\setlength{\tabcolsep}{5pt}
\begin{tabular}{lcc}
\toprule
Fusion method & mAP$_{50}$ & mAP$_{50:95}$ \\
\midrule
WBF      & $\mathbf{0.6932}$ & $0.3801$ \\
NMS      & $0.6924$          & $0.3816$ \\
Soft-NMS & $0.6929$          & $\mathbf{0.3880}$ \\
\bottomrule
\end{tabular}
\end{table}
We evaluated downstream detection using YOLO11n under four training protocols: Raw-only ($M_R$), Raw+Pareto ($M_P$), Raw+Exposure ($M_E$), and shared Raw+Pareto+Exposure ($M_S$). The Raw-only detector model provides the baseline, while the method-specific models $M_P$ and $M_E$ measure performance when training with their respective representation families. The shared model $M_S$ generates predictions for both families using identical detector weights, thereby providing a controlled comparison between their prediction sets.

Table~\ref{tab:downstream_cross_detector} shows that Raw+Pareto outperforms Raw+Exposure on all three datasets in both the method-specific and shared-detector protocols. Under the shared protocol, both families are evaluated using identical detector weights,
and Pareto obtains higher $\mathrm{mAP}_{50}$ and $\mathrm{mAP}_{50:95}$ in every dataset. This controlled comparison
shows that retaining the objectives separately and exploring preference-directed trade-offs provides more useful downstream representations than combining the objectives through fixed scalarization and varying only the target exposure value. Relative to Raw-only detection, Shared Pareto achieves the highest overall $\mathrm{mAP}_{50}$ and $\mathrm{mAP}_{50:95}$ on ExDark and LLVIP.
On DarkFace, however, Pareto remains higher than Exposure but does not exceed the separately trained Raw-only detector. The downstream effect of Pareto is therefore dataset-dependent. As established in Section \ref{pareto}, Pareto recovers more complementary objects than Exposure, but the DarkFace results show that this additional recovery does not necessarily increase mAP.
\begin{table*}[t]
\centering
\caption{Downstream detection performance using YOLO11n and RT-DETR-L under the method-specific and shared-detector protocols.
Results are reported as mean $\pm$ standard deviation over three seeds. Raw-only results use direct predictions, while the remaining settings combine Raw and enhanced-view predictions using WBF.}
\label{tab:downstream_cross_detector}
\small 
\setlength{\tabcolsep}{3pt}
\begin{tabular}{llcccc}
\toprule
& &
\multicolumn{2}{c}{YOLO11n} &
\multicolumn{2}{c}{RT-DETR-L} \\
\cmidrule(lr){3-4}
\cmidrule(lr){5-6}
Dataset & Evaluation setting
& mAP$_{50}$ & mAP$_{50:95}$
& mAP$_{50}$ & mAP$_{50:95}$ \\
\midrule

\multirow{5}{*}{ExDark}
& Raw-only ($M_R$)
& $0.6636\pm0.0065$ & $0.4076\pm0.0040$
& $0.7348\pm0.0052$ & $\mathbf{0.4676\pm0.0015}$ \\
& Raw+Pareto ($M_P$)
& $0.6807\pm0.0044$ & $0.4106\pm0.0029$
& $0.7438\pm0.0011$ & $0.4667\pm0.0029$ \\
& Raw+Exposure ($M_E$)
& $0.6769\pm0.0010$ & $0.4058\pm0.0006$
& $0.7437\pm0.0021$ & $0.4640\pm0.0022$ \\
& Shared Pareto ($M_S$)
& $\mathbf{0.6836\pm0.0038}$ & $\mathbf{0.4109\pm0.0007}$
& $0.7410\pm0.0101$ & $0.4632\pm0.0068$ \\
& Shared Exposure ($M_S$)
& $0.6816\pm0.0072$ & $0.4090\pm0.0029$
& $\mathbf{0.7442\pm0.0072}$ & $0.4647\pm0.0047$ \\
\midrule

\multirow{5}{*}{DarkFace}
& Raw-only ($M_R$)
& $\mathbf{0.4802\pm0.0035}$ & $\mathbf{0.1997\pm0.0013}$
& $0.6013\pm0.1045$ & $0.2646\pm0.0611$ \\
& Raw+Pareto ($M_P$)
& $0.4749\pm0.0008$ & $0.1917\pm0.0003$
& $\mathbf{0.6432\pm0.0027}$ & $\mathbf{0.2858\pm0.0004}$ \\
& Raw+Exposure ($M_E$)
& $0.4562\pm0.0015$ & $0.1844\pm0.0007$
& $0.5990\pm0.0153$ & $0.2607\pm0.0094$ \\
& Shared Pareto ($M_S$)
& $0.4726\pm0.0030$ & $0.1870\pm0.0011$
& $0.5902\pm0.0514$ & $0.2487\pm0.0319$ \\
& Shared Exposure ($M_S$)
& $0.4479\pm0.0028$ & $0.1788\pm0.0019$
& $0.5545\pm0.0471$ & $0.2364\pm0.0265$ \\
\midrule

\multirow{5}{*}{LLVIP}
& Raw-only ($M_R$)
& $0.8798\pm0.0092$ & $0.5004\pm0.0072$
& $0.8996\pm0.0040$ & $\mathbf{0.5176\pm0.0048}$ \\
& Raw+Pareto ($M_P$)
& $0.8814\pm0.0014$ & $0.4987\pm0.0035$
& $0.8969\pm0.0068$ & $0.5057\pm0.0044$ \\
& Raw+Exposure ($M_E$)
& $0.8807\pm0.0049$ & $0.4923\pm0.0024$
& $0.9000\pm0.0045$ & $0.5093\pm0.0075$ \\
& Shared Pareto ($M_S$)
& $\mathbf{0.8840\pm0.0040}$ & $\mathbf{0.5012\pm0.0072}$
& $\mathbf{0.9014\pm0.0082}$ & $0.5094\pm0.0057$ \\
& Shared Exposure ($M_S$)
& $0.8814\pm0.0045$ & $0.4993\pm0.0078$
& $0.9013\pm0.0048$ & $0.5107\pm0.0066$ \\
\bottomrule
\end{tabular}
\end{table*}

To determine how prediction fusion affects the conversion of complementary detections into final detection performance, we compared
WBF, NMS, and Soft-NMS. Table~\ref{tab:fusion_ablation} shows that WBF obtains the highest average validation $\mathrm{mAP}_{50}$, whereas
Soft-NMS obtains the highest average $\mathrm{mAP}_{50:95}$. We retain WBF for the subsequent fusion experiments because it achieves the highest average validation $\mathrm{mAP}_{50}$ and directly combines the coordinates and confidence scores of overlapping
predictions across the aligned views. Soft-NMS achieved the highest average $\mathrm{mAP}_{50:95}$, indicating that it remains
competitive when performance is evaluated over stricter localization thresholds. We then analyze the behavior of WBF using the diagnostics in Table~\ref{tab:wbf_diagnostics} where retention is the proportion of ground-truth objects recovered by at least one input view that remain recovered after fusion, precision the proportion of fused predictions that are correct, recall the proportion of annotated objects recovered by the fused predictions, and FP/image the average number of unmatched fused predictions per test image. These diagnostics were computed using the same confidence threshold of $0.25$ and class-wise one-to-one ground-truth matching at IoU $\geq0.50$ described in the Experimental Setup.

We observed that Pareto fusion retains a larger proportion of the objects available across its input views and achieves higher recall than Exposure on all three datasets. Its retention advantage is $5.00$, $6.52$, and $8.43$ percentage points on ExDark, DarkFace, and LLVIP, respectively. However, this gain is accompanied by lower precision and more false positives per image. WBF therefore preserves more of the complementary detections supplied by the Pareto views, but it does not remove all incorrect predictions introduced across those views. This recall--precision trade-off explains why stronger object complementarity does not necessarily yield a larger improvement in mAP, particularly on DarkFace.

Finally, we applied the validation-guided selection procedure in Section \ref{validation-guided-pareto} to identify a compact Pareto fusion set for each dataset. All candidate enhancement models and the Raw-trained screening detector were trained using only the training split. Subset selection was then performed exclusively on the validation set, without updating either the enhancement models or the screening detector. The procedure selected $Y_4$ for ExDark and LLVIP-visible and $Y_1$ for Dark Face. After fixing these selections, new downstream detectors were trained using balanced Raw+$Y_4$, Raw+$Y_1$, and Raw+$Y_4$ schedules, respectively. Predictions from Raw and the selected representation were combined using WBF. Appendix Table~\ref{tab:compact_selection} shows the test-set performance of these compact pipelines alongside the independently trained Raw-only and complete Raw+$Y_0$--$Y_4$ pipelines. Compact Pareto reduces the required detector passes from six to two per image.  Because complementary detections are distributed across $Y_0$--$Y_4$, selecting one representation is not expected to reproduce all information available to complete-family fusion. Relative to Complete Pareto, Compact Pareto has $\mathrm{mAP}_{50}$ lower by $0.0173$ on ExDark and $0.0272$ on Dark Face, but higher by $0.0069$ on LLVIP-visible. Its $\mathrm{mAP}_{50:95}$ is lower by $0.0096$, $0.0175$, and $0.0014$, respectively. Compared with the Raw reference, Compact Pareto approximately matches $\mathrm{mAP}_{50}$ on ExDark, improves it by $0.0085$ on LLVIP-visible, and remains lower on Dark Face. It does not exceed Raw in $\mathrm{mAP}_{50:95}$. Validation-guided selection therefore identifies a lower-cost compact Pareto configuration, although its benefit over Raw-only detection remains dataset- and metric-dependent.

\subsection{Cross-detector transfer}
The Pareto representations are generated using detection guidance from the frozen YOLO11n detector $D_\phi$. To determine whether their downstream utility depends on this detector architecture, we repeated the detection experiments using RT-DETR-L as $D_\psi$. RT-DETR-L was not involved in LE--CE optimization or Pareto exploration. We used the same Raw-only, Raw+Pareto, Raw+Exposure, and shared-detector protocols and report results over three seeds. The shared RT-DETR-L detector provides a controlled comparison because Pareto and Exposure predictions are generated using identical detector weights. In Table~\ref{tab:downstream_cross_detector} we show that the YOLO11n-guided Pareto representations retain useful downstream detection information when transferred to RT-DETR-L. The strongest mean improvement occurs on DarkFace, where Raw+Pareto achieves the highest RT-DETR-L performance, exceeding Raw-only by $0.0419$ in $\mathrm{mAP}_{50}$ and $0.0212$ in $\mathrm{mAP}_{50:95}$, and Raw+Exposure by $0.0442$ in $\mathrm{mAP}_{50}$ and $0.0251$ in $\mathrm{mAP}_{50:95}$. Under the shared-detector setting, Pareto also exceeds Exposure for both metrics, showing that the improvement persists when both families are evaluated using identical detector weights. On ExDark, Raw+Pareto improves $\mathrm{mAP}_{50}$ over Raw-only and is numerically higher than Raw+Exposure for both metrics, although its $\mathrm{mAP}_{50:95}$ remains slightly below Raw-only. On LLVIP, shared Pareto achieves the highest $\mathrm{mAP}_{50}$ among the RT-DETR-L settings, while Raw-only retains the highest $\mathrm{mAP}_{50:95}$. These results show that preference-directed Pareto representations can transfer beyond the YOLO11n architecture used during enhancement optimization. The transfer benefit is strongest on DarkFace and remains dependent on the detector, dataset, evaluation setting, and metric.

\subsection{Ablation}
\begin{table*}[thb]
\centering
\caption{Architectural ablation of the LE-CE architecture on ExDark. $R_{\mathrm{res}}$ denotes the dark-region residual-variation ratio, with values closer to $1$ indicating less change in residual variation relative to the Raw images.}
\label{tab:architecture_ablation}
\small
\setlength{\tabcolsep}{5pt}
\begin{tabular}{lccccccc}
\toprule
& \multicolumn{3}{c}{Image diagnostics}
& \multicolumn{4}{c}{Detection} \\
\cmidrule(lr){2-4}
\cmidrule(lr){5-8}
Variant
& BRISQUE
& Dark pixels (\%)
& $R_{\mathrm{res}}\!\rightarrow\!1$
& Precision
& Recall
& mAP$_{50}$
& mAP$_{50:95}$ \\
\midrule
LE only
& 37.46 & 72.48 & $1.131$
& 0.722 & $0.602$
& $0.663$ & $0.403$ \\

LE--CE, no gate
& $34.69$ & $58.96$ & 1.449
& 0.712 & 0.591
& 0.652 & 0.396 \\

LE--CE, gated
& 37.01 & 71.91 & 1.159
& $0.737$ & 0.589
& 0.662 & 0.402 \\

Full LE--CE
& 37.27 & 72.38 & 1.147
& 0.735 & 0.593
& 0.662 & 0.402 \\
\bottomrule
\end{tabular}
\end{table*}
We conducted the architectural ablation on ExDark using the same data split, target exposure, and optimization settings for all variants. We compared LE only, LE-CE without gating, gated LE-CE without noise awareness, and the full noise-aware model, thereby isolating the effects of contrast enhancement, gated fusion, and noise awareness.

As shown in Table~\ref{tab:architecture_ablation}, ungated contrast enhancement reduced dark-pixel percentage but increased residual variation and lowers $\mathrm{mAP}_{50}$ from $0.663$ to $0.652$. Gated fusion reduces the residual-variation ratio $R_{\mathrm{res}}$ from $1.449$ to $1.159$ and restores $\mathrm{mAP}_{50}$ to $0.662$. The full model maintains comparable detection performance and further reduces $R_{\mathrm{res}}$ to $1.147$. These results support the gate as a stabilizing component. 
Additional repeated-run ablations isolating the individual noise-awareness components are reported in Appendix Table~\ref{tab:noise_awareness_ablation}.

\section{Conclusion}
\label{conclusion}

We introduced a detector-aware, preference-guided framework for generating multiple low-light representations from a six-objective
LE-CE formulation. We primarily observed that varying objective preferences exposes complementary object evidence that is not obtained by combining the objectives through fixed scalarization and varying only the target exposure. Across ExDark, DarkFace, and LLVIP, the Pareto family consistently achieved higher beyond-Raw and family-exclusive recovery than the matched multi-exposure baseline. The representation contributing the most exclusive recoveries also varied across datasets, confirming that no single enhancement was uniformly preferable.

The downstream results clarify both the value and limitation of this complementarity. Pareto fusion consistently outperformed Exposure fusion with YOLO11n and retained cross-detector utility with RT-DETR-L, with the strongest cross-detector benefit observed on DarkFace. However, its gains over Raw-only detection were dataset-dependent, highlighting the need for fusion methods that preserve complementary detections while controlling false positives. The architectural and fusion ablations further showed that gated LE--CE controls residual variation and that the final benefit depends on how predictions are combined. Validation-guided selection also identified compact single-representation configurations that reduced detector passes from six to two, providing a lower-cost alternative to complete-family fusion with dataset- and metric-dependent performance.

These findings establish that the value of Pareto-guided enhancement lies in producing a set of distinct, detector-relevant representations rather than one universally optimal image. Realizing their full downstream benefit requires selecting and combining the available evidence according to the dataset and detector. Future work will therefore investigate representation-adaptive fusion to more effectively translate complementary recovery into final detection performance.

\section{Acknowledgment}
\noindent This work was supported by the German Federal Ministry of Education and Research (BMBF) funded AI junior research group ‘‘Multicriteria Machine Learning’’. 

\bibliographystyle{IEEEtran}
\bibliography{main}

\clearpage
\setcounter{page}{1}

\appendices

\section{LE-CE architecture specifics}
\label{archi}
LE-CE uses a six-layer fully convolutional feature extractor without pooling, normalization, or upsampling. Its six $3\times3$ convolutional layers preserve spatial resolution using a unit stride and padding. The first four layers produce 32-channel feature maps. The fifth layer receives the concatenated outputs of the third and fourth layers, while the sixth receives the concatenated outputs of the second and fifth layers. The outputs of the first and sixth layers are then concatenated to form the shared 64-channel representation $F$. Two $3\times3$ prediction heads independently map $F$ to the 24-channel LE and CE coefficient tensors, each containing eight three-channel RGB curve maps with $\tanh$ activation. The LE curves first produce the light-enhanced image with noise-awareness $Y_{\mathrm{LE}}$, after which the CE curves produce $Y_{\mathrm{CE}}$. For content-dependent fusion, shared features are concatenated with brightness, contrast, noise-prior, and headroom maps to form the 68-channel tensor $[F,B,C,N,H]$. A convolution $1\times1$ followed by a sigmoid predicts the single-channel CE gate $W_{\mathrm{CE}}$, which controls the fusion of the value-domain of $Y_{\mathrm{LE}}$ and $Y_{\mathrm{CE}}$. The fused result is finally pixel-wise mixed with the raw image using a deterministic luminance-derived map to obtain $Y$. The complete network contains $93{,}333$ trainable parameters and requires approximately $6.10$ GMAC ($12.20$ GFLOPs) for one $256\times256$ input. The computational time cost of training on the ExDark and DarkFace for both the Pareto and Exposure  enhancement representations is illustrated in Fig.~\ref{fig-time}.

\section{Zero-Reference Enhancement Losses}
\label{app:enhancement_losses}

For completeness, the four zero-reference enhancement losses adopted from \cite{zerodce} are summarized below using the notation of
the original formulation.

\paragraph{Colour constancy.}
\[L_{\mathrm{col}}=\sum_{\forall (p,q)\in\varepsilon}\left(J^p-J^q\right)^2,\] \[\varepsilon=\{(R,G),(R,B),(B,G)\},\]
where $J^p$ denotes the mean intensity of the color channel $p$ in the enhanced image.

\paragraph{Spatial consistency.}
\[L_{\mathrm{spa}}=\frac{1}{K}\sum_{i=1}^{K}\sum_{j\in\Omega(i)}\left(|Y_i-Y_j|-|I_i-I_j|\right)^2.\]

\paragraph{Exposure control.}
\[L_{\mathrm{exp}}=\frac{1}{M}\sum_{i=1}^{M}|Y_i-E|.\]

\paragraph{Illumination smoothness.}
\[L_{\mathrm{tv}}=\frac{1}{N}\sum_{n=1}^{N}\sum_{c\in\{R,G,B\}}\left(|\nabla_x A_n^c|+|\nabla_y A_n^c|\right)^2.\]

\begin{table}[htbp]
    \centering
    \caption{Breakdown of the train, validation and test split of the datasets.}
    \label{data-table}
    \normalsize
    \setlength{\tabcolsep}{12pt}
    \begin{tabular}{|l|r|r|r|}
        \hline
        \textbf{Dataset} & \textbf{Train} & \textbf{Validation} & \textbf{Test} \\ \hline
        ExDark & 3,000 & 1,800 & 2,563 \\ \hline
        DarkFace & 3,187 & 1,913 & 900 \\ \hline
        LLVIP & 7,515 & 4,510 & 3,463 \\ \hline
    \end{tabular}
\end{table}

\section{PPE implementation settings}
\label{ppeset}
\begin{figure}[ht]
  \vskip 0.2in
  \begin{center}
    \centerline{\includegraphics[width=\columnwidth]{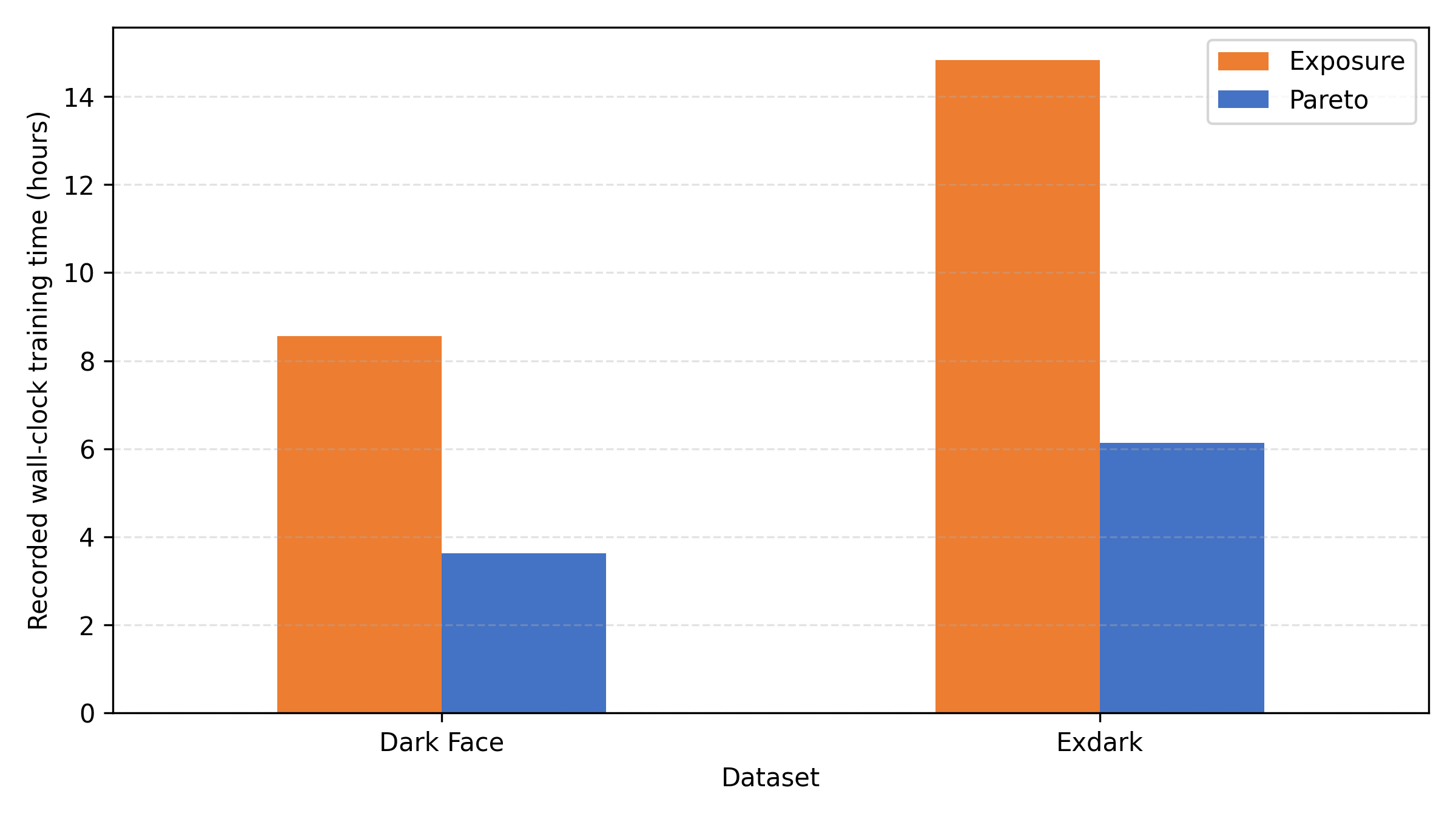}}
    \caption{PPE training time on ExDark and DarkFace. Times include initial Pareto-critical training and the four predictor–corrector branches.}
    \label{fig-time}
  \end{center}
\end{figure}

The initial Pareto-critical solution $Y_0$ was trained for 50 epochs using SGD with a learning rate of $10^{-3}$, momentum $0.9$, weight decay $10^{-4}$, and batch size 16. Each of the four predefined preference directions was then processed using at most seven predictor iterations followed by at most five corrector epochs. The predictor used an initial normalized parameter-space step of $0.1$, with its gradient estimate calculated from one quarter of the training batches and updated using momentum $0.9$. The tangent-space systems were solved using MINRES with at most 50 iterations and Hessian-vector-product (HVP) damping of $0.1$, using an HVP batch size of one. If the initial predictor failed to improve all preference-selected objectives relative to $Y_0$, it was restarted from $Y_0$ with backtracking. The backtracking search used a reduction factor of $0.5$, an Armijo coefficient of $10^{-4}$, and a minimum step of $10^{-12}$. The corrector used normalized MGDA updates and stopped when it preserved the selected improvements relative to $Y_0$ while improving at least one additional objective relative to the predictor. All experiments used six objectives, five reported solutions ($Y_0$–$Y_4$), split seed 24, and a validation ratio of 0.375.
In Figure \ref{fig-time} we show the measured wall-clock time required to generate the five Pareto solutions. PPE training required $368.27$ minutes on ExDark and $217.24$ minutes on DarkFace. LLVIP is omitted because its recorded wall-clock duration included external network/filesystem delay and was not a valid compute-time measurement.

\section{Scheduling}
\label{scheduling}

\begin{itemize}
    \item \textbf{Balanced representation scheduling:}
Let each training image $I_i$ have $J$ enhanced representations $\{Y_i^1,\ldots,Y_i^J\}$. The available views are
\[\mathcal V_i=\{I_i,Y_i^1,\ldots,Y_i^J\}.\]
For each image $i$, a seeded random permutation $S_i$ of its $J+1$ views was generated once. At epoch $e$, the selected view was
\[X_i^{(e)} =\mathcal V_i\left[S_i\left(e\bmod(J+1)\right)\right].\]
Each underlying image therefore contributed one training sample per epoch. Over every $J+1$-epoch cycle, the detector saw its Raw image and every enhanced representation exactly once. The permutation differed across images and random seeds, preventing all images from presenting the same representation during the same epoch. The dataset size and number of optimizer steps per epoch consequently remained unchanged.

For Raw+Pareto training, the available views are
\[\mathcal V_i^{P} = \{I_i,Y_{i,0},\ldots,Y_{i,4}\},\]
where $Y_{i,0}$ is the initial Pareto representation and $Y_{i,1},\ldots,Y_{i,4}$ are preference-directed representations. For Raw+Exposure training,
\[\mathcal V_i^{E}= \{I_i,Y_{i,1}^{E},\ldots,Y_{i,5}^{E}\}.\]
Thus, with five enhanced views, each image appeared once as Raw and once under every enhanced view during each six-epoch scheduling cycle.

\item \textbf{Balanced-family sampling:}
The shared detector uses balanced-family sampling rather than the preceding per-image cycle of the balanced scheduling. Each training-image slot is assigned a family label from \[\mathcal F=\{\mathrm{Raw},\mathrm{Pareto},\mathrm{Exposure}\}.\] For $|n_{\mathrm{tr}}|$ number of training-image slots per epoch, the family counts satisfied \[n_{\mathrm{Raw}}\approx n_{\mathrm{Pareto}} \approx n_{\mathrm{Exposure}} \approx \frac{|n_{\mathrm{tr}}|}{3},\] with the counts differing by at most one. The family assignments are shuffled independently at every epoch using seed $s+e$. Within the Pareto and Exposure families, the five view indices are distributed as evenly as possible and shuffled across their assigned image slots.

The shared detector therefore receives one representation per original image per epoch, balanced exposure to the three representation families, and an unchanged number of optimizer steps. The same detector weights are then used for the Pareto-versus-Exposure comparison.
\end{itemize}

A fixed seed of 24 is used for dataset partitioning and enhancement-model training. Downstream detector experiments, including the method-specific and shared-detector protocols, are repeated using seeds 0, 1, and 2. Results are reported as mean and standard deviation.

\section{Metrics}
\label{metrics}
Let $Y$ denote an enhanced RGB image, $I$ its raw counterpart, and $n$ the number of pixels. RGB values are scaled to $[0,1]$. Luminance is defined as
\[L_Y(p)=0.299Y_R(p)+0.587Y_G(p)+0.114Y_B(p).\]
The diagnostic statistics are:
\begin{itemize}
    \item \textbf{Mean luminance:}  \[\bar L_Y=\frac{1}{n}\sum_p L_Y(p),\]
    \item  \textbf{Dark-pixel rate:} \[D(Y)=\frac{100}{n}\sum_p\mathbf 1[L_Y(p)<0.20],\]
    \item \textbf{Saturated-pixel rate:} \[S(Y)=\frac{100}{n}\sum_p\mathbf 1\!\left[\max_cY_c(p)\geq\frac{250}{255}\right].\]
    \item \textbf{RGB mean-gap colour statistic:} let \[\mu_c=\frac{1}{n}\sum_pY_c(p).\] \[C(Y)=\frac{|\mu_R-\mu_G|+|\mu_R-\mu_B|+|\mu_G-\mu_B|}{3}.\]
    \item \textbf{Dark-region residual-variation ratio:} Let the dark low-texture mask derived from the raw image be
\[M=\left\{p:L_I(p)<0.30,\;\left\|\nabla G_{5\times5}(L_I)(p)\right\|<0.08\right\}.\] The residual variation of image $X\in\{I,Y\}$ within this mask is defined as \[\sigma_X=\operatorname{std}_{p\in M}\left[L_X(p)-G_{5\times5}(L_X)(p)\right].\] The residual-variation ratio between the enhanced and raw images is then \[R(Y,I)=\frac{\sigma_Y}{\max(\sigma_I,10^{-6})}.\]
Values above $1$ indicate increased residual variation relative to the raw image, while values below $1$ indicate reduced residual variation.
\end{itemize}

\section{Downstream Detector Configuration}
\label{det_config}
YOLO11n was used as the primary downstream detector, while RT-DETR-L was used for cross-architecture evaluation. The detectors were initialized from the Ultralytics pretrained \texttt{yolo11n.pt} and \texttt{rtdetr-l.pt} checkpoints and trained for 80 epochs at $640\times640$. YOLO11n used a batch size of 16 and deterministic training, whereas RT-DETR-L used a batch size of 4 and nondeterministic training. Both used four data-loader workers, automatic mixed precision, a maximum of 300 predictions per image, and detector-training seeds $\{0,1,2\}$. The optimizer was selected automatically by Ultralytics, and the checkpoint with the best validation performance was retained. Unless otherwise stated, detector-loss and augmentation settings followed the defaults of Ultralytics version~\texttt{[v8.4.90]}. These detector-loss settings are independent of the scaling coefficients applied to the LE--CE objectives. The detector-training protocols, representation scheduling, WBF configuration, and object-recovery procedure are defined in the Experimental Setup in the main paper.

\section{ Additional Results}
 Tables \ref{tab:view_diversity_exdark}--\ref{tab:view_diversity_llvip} report view-level complementarity using the method-specific detectors. View-exclusive recovery counts ground-truth objects recovered by one view but by none of the other views within the same representation family. The contribution is not distributed equally across the Pareto views. $Y_1$ recovered the largest number of view-exclusive objects on ExDark, whereas $Y_4$ contributed the most on DarkFace. On LLVIP, $Y_1$ had the largest Pareto view-exclusive count. This variation indicates that no single Pareto view consistently provides the greatest complementary contribution across datasets, supporting the retention of multiple objective trade-offs.
\begin{figure}[hbt]
  \vskip 0.2in
  \begin{center}
    \centerline{\includegraphics[width=\columnwidth]{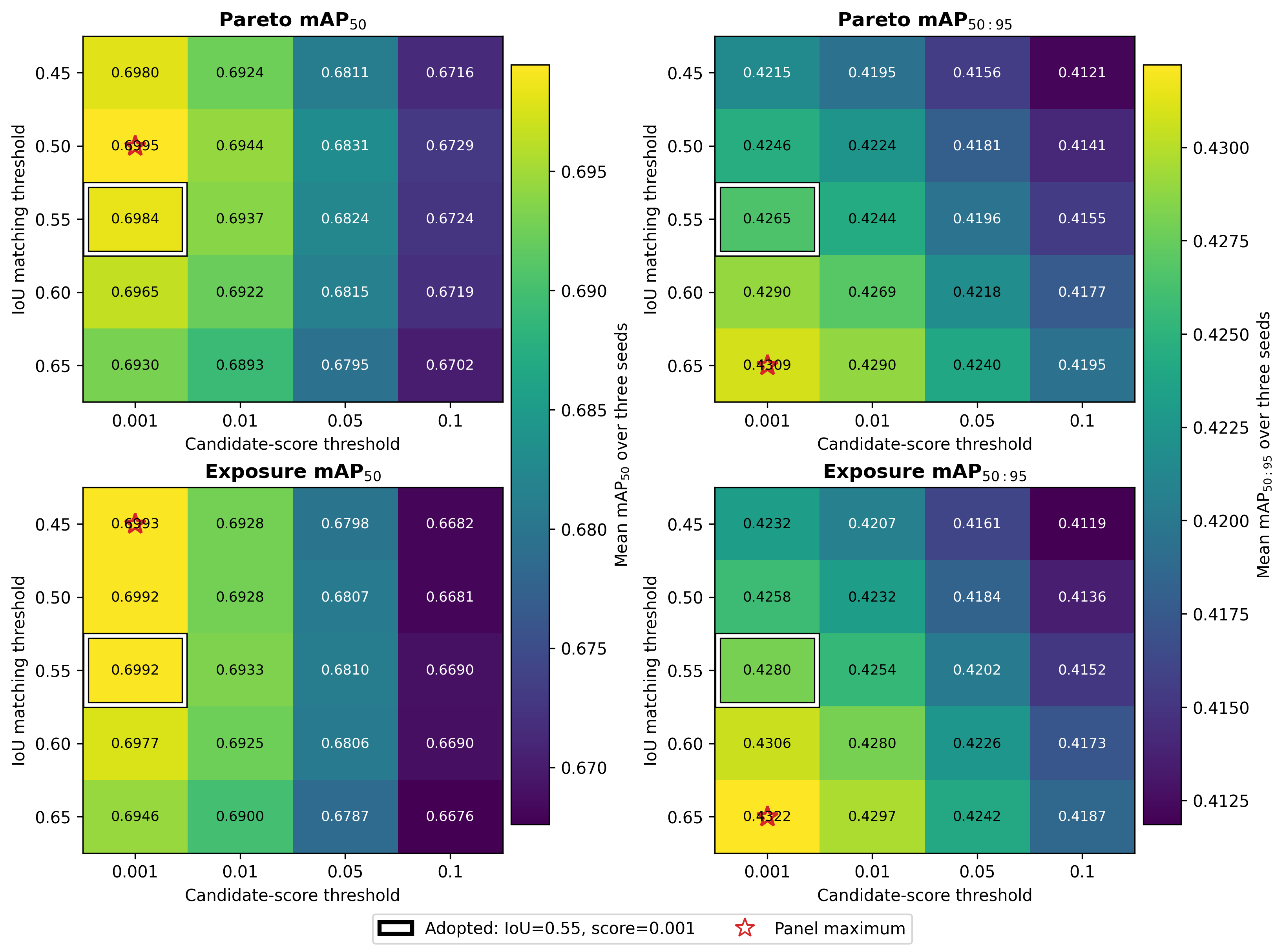}}
    \caption{WBF threshold sensitivity on the ExDark validation split wit Rows as the box-matching IoU threshold and columns as the candidate-score threshold. Each cell shows the mean over three seeds. Black outlines indicate the configuration used in the principal experiments, $(0.55,0.001)$, and the stars mark the maximum in each panel. The adopted configuration remains closer to the highest mAP$_{50}$, while higher box-matching thresholds favour mAP$_{50:95}$.}
    \label{fig:wbf_sensitivity}
  \end{center}
\end{figure}

\begin{figure*}[t]
  \centering
  \includegraphics[width=1\textwidth]{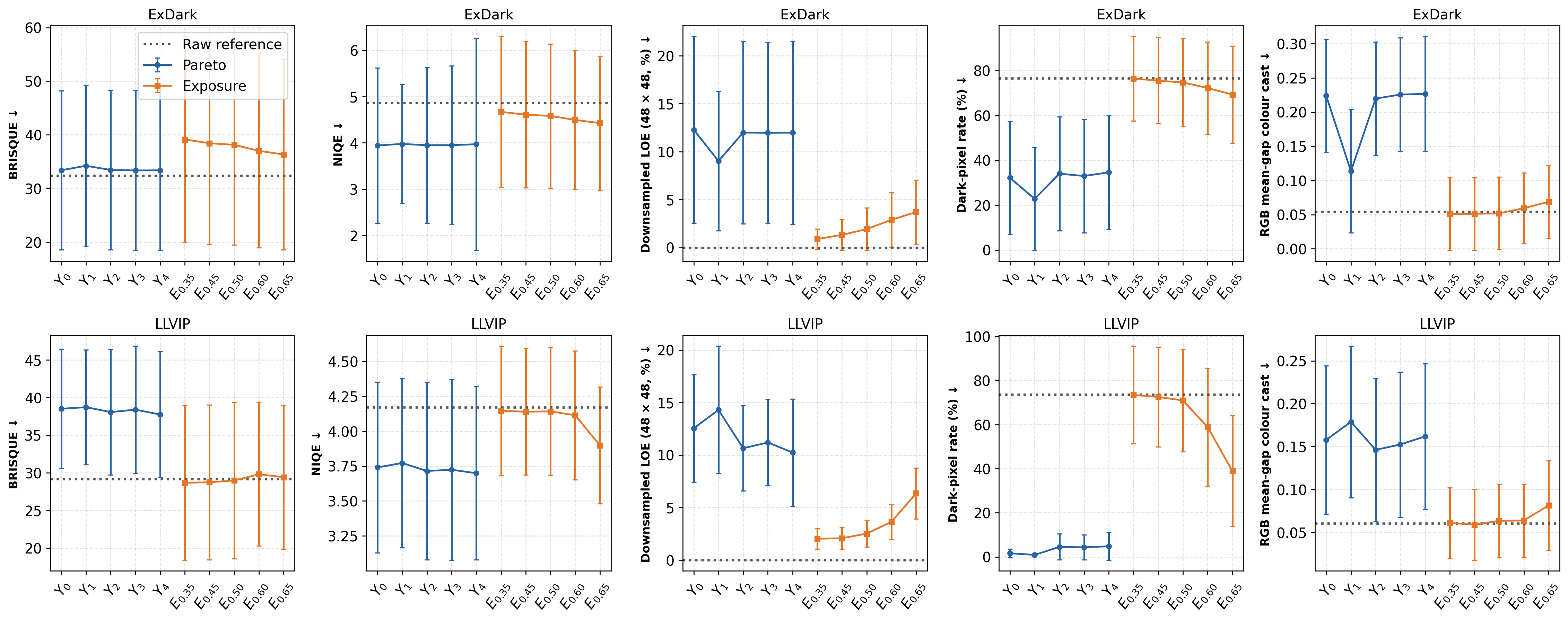}
  \caption{Image-quality characteristics of the Pareto and Exposure representations on ExDark and LLVIP datasets.  Rows
correspond to the two datasets. From left to right, the panels show BRISQUE, NIQE, downsampled LOE ($48\times48$), dark-pixel percentage, and RGB mean gap. Blue circles are the Pareto representations $Y_0$--$Y_4$, and orange squares are the exposure representations generated from the different targets in the set $E$. Each marker shows the mean across images, and its vertical error bar shows the corresponding standard deviation. The dotted horizontal line in each panel indicates the mean value for the Raw images.}
\label{fig:image_quality_appendix}
\end{figure*}

\begin{table*}[t]
\centering
\caption{Image-quality comparison with existing LLIE methods across datasets. Pareto and Exposure results are reported as ranges across their five representations. Lower values are better.}
\label{tab:image_quality}
\footnotesize
\setlength{\tabcolsep}{4pt}
\begin{tabular}{llccccc}
\toprule
Dataset & Method
& BRISQUE$\downarrow$
& NIQE$\downarrow$
& Dark (\%)$\downarrow$
& RGB gap$\downarrow$
& $\mathrm{LOE}_{48\times48}\downarrow$ \\
\midrule

\multirow{7}{*}{ExDark}
& Raw             & 32.37 & 4.87 & 76.57 & 0.055 & 0.00 \\
& Zero-DCE        & 34.16 & 4.01 & 31.15 & 0.097 & 5.00 \\
& Zero-DCE++      & 31.65 & 4.08 & 33.19 & 0.096 & 5.99 \\
& EnlightenGAN    & 25.36 & 3.86 & 28.15 & 0.143 & 13.32 \\
& Retinexformer   & 18.03 & 4.11 & 48.90 & 0.086 & 3.18 \\
& Exposure range  & 36.32--39.14 & 4.43--4.67
                  & 69.30--76.41 & 0.051--0.069 & 0.88--3.69 \\
& Pareto range    & 33.36--34.23 & 3.94--3.98
                  & 22.77--34.63 & 0.113--0.227 & 9.02--12.28 \\
\midrule

\multirow{7}{*}{DarkFace}
& Raw             & 32.47 & 4.55 & 92.72 & 0.008 & 0.00 \\
& Zero-DCE        & 26.52 & 3.44 & 66.43 & 0.030 & 2.91 \\
& Zero-DCE++      & 24.73 & 3.40 & 67.23 & 0.034 & 3.36 \\
& EnlightenGAN    & 11.34 & 2.67 & 62.31 & 0.062 & 17.63 \\
& Retinexformer   & 12.97 & 3.05 & 55.26 & 0.039 & 3.90 \\
& Exposure range  & 62.32--63.61 & 5.36--5.46
                  & 92.67--92.71 & 0.008--0.009 & 0.47--0.90 \\
& Pareto range    & 20.50--30.17 & 2.50--2.86
                  & 26.06--44.69 & 0.051--0.082 & 4.34--7.52 \\
\midrule

\multirow{7}{*}{LLVIP}
& Raw             & 29.18 & 4.17 & 73.59 & 0.061 & 0.00 \\
& Zero-DCE        & 29.75 & 3.40 & 7.92  & 0.142 & 7.05 \\
& Zero-DCE++      & 26.68 & 3.41 & 10.49 & 0.127 & 7.45 \\
& EnlightenGAN    & 27.99 & 3.53 & 2.22  & 0.196 & 17.43 \\
& Retinexformer   & 5.49  & 3.74 & 20.09 & 0.117 & 4.66 \\
& Exposure range  & 28.69--29.82 & 3.90--4.15
                  & 38.92--73.44 & 0.059--0.081 & 2.03--6.35 \\
& Pareto range    & 37.74--38.72 & 3.70--3.77
                  & 0.89--4.79 & 0.146--0.179 & 10.24--14.30 \\
\bottomrule
\end{tabular}
\end{table*}

\begin{table*}[t]
\centering
\caption{Additional image diagnostics across datasets. Pareto and Exposure results are reported as ranges across their five representations. The residual-variation ratio is measured relative to the Raw image, whose reference value is $1$.}
\label{tab:appendix_diagnostics}
\footnotesize
\setlength{\tabcolsep}{7pt}
\begin{tabular}{llccc}
\toprule
Dataset & Method
& Mean luminance
& Saturated pixels (\%)
& Residual-variation ratio \\
\midrule

\multirow{7}{*}{ExDark}
& Raw                    & 0.146 & 1.488 & 1.000 \\
& Zero-DCE               & 0.340 & 1.805 & 3.308 \\
& Zero-DCE++             & 0.348 & 2.254 & 3.303 \\
& EnlightenGAN           & 0.375 & 8.315 & 2.834 \\
& Retinexformer          & 0.283 & 5.284 & 1.924 \\
& Exposure               & 0.148--0.171 & 1.408--1.437 & 1.025--1.231 \\
& Pareto ($Y_0$--$Y_4$)
                         & 0.317--0.406 & 1.658--2.919 & 2.876--4.337 \\
\midrule

\multirow{7}{*}{DarkFace}
& Raw                    & 0.053 & 0.206 & 1.000 \\
& Zero-DCE               & 0.179 & 0.301 & 4.797 \\
& Zero-DCE++             & 0.186 & 0.522 & 4.897 \\
& EnlightenGAN           & 0.214 & 1.247 & 3.995 \\
& Retinexformer          & 0.247 & 1.570 & 3.677 \\
& Exposure               & 0.054--0.054 & 0.208--0.210 & 0.935--0.957 \\
& Pareto ($Y_0$--$Y_4$)
                         & 0.332--0.484 & 1.248--6.870 & 8.593--14.422 \\
\midrule

\multirow{7}{*}{LLVIP}
& Raw                    & 0.175 & 1.030 & 1.000 \\
& Zero-DCE               & 0.423 & 1.238 & 2.491 \\
& Zero-DCE++             & 0.433 & 1.425 & 2.614 \\
& EnlightenGAN           & 0.516 & 9.673 & 2.432 \\
& Retinexformer          & 0.358 & 2.566 & 1.922 \\
& Exposure               & 0.177--0.277 & 1.000--1.009 & 1.014--1.569 \\
& Pareto ($Y_0$--$Y_4$)
                         & 0.480--0.558 & 1.102--1.165 & 3.068--3.389 \\
\bottomrule
\end{tabular}
\end{table*}

\begin{table*}[t]
\centering
\caption{View-level object recovery using the method-specific Pareto and Exposure detectors on ExDark dataset. Correct GT is the number of
annotated objects recovered by the indicated view. View-exclusive GT is the number recovered by that view but by no other view within the corresponding Raw-plus-enhanced representation set. Mean pairwise Jaccard measures the average overlap between the recovered-object set of the indicated view and those of the other views in the same set. The Pareto and Exposure sections use their respective method-specific detectors; consequently, each Raw rows is therefore the baseline for its corresponding detector and enhanced family. Values are reported as mean $\pm$ standard deviation over three detector seeds.}
\label{tab:view_diversity_exdark}
\small
\setlength{\tabcolsep}{8pt}
\begin{tabular}{llrrr}
\toprule
Family & View &
Correct GT &
View-exclusive GT &
Mean pairwise Jaccard \\
\midrule
Pareto
& Raw   & $5095.0 \pm 31.1$ & $237.7 \pm 15.8$ & $0.865 \pm 0.004$ \\
& $Y_0$ & $5063.0 \pm 20.7$ & $11.3 \pm 0.6$   & $0.932 \pm 0.004$ \\
& $Y_1$ & $4899.0 \pm 35.6$ & $83.0 \pm 11.3$  & $0.885 \pm 0.005$ \\
& $Y_2$ & $5067.7 \pm 14.6$ & $8.7 \pm 3.8$    & $0.934 \pm 0.004$ \\
& $Y_3$ & $5063.3 \pm 17.1$ & $7.0 \pm 1.7$    & $0.935 \pm 0.004$ \\
& $Y_4$ & $5062.3 \pm 17.4$ & $8.7 \pm 3.2$    & $0.933 \pm 0.004$ \\
\midrule
Exposure
& Raw        & $5128.0 \pm 21.0$ & $117.0 \pm 7.0$ & $0.911 \pm 0.001$ \\
& $E_{0.35}$ & $5016.3 \pm 52.3$ & $19.7 \pm 5.5$  & $0.931 \pm 0.001$ \\
& $E_{0.45}$ & $5024.3 \pm 27.1$ & $19.0 \pm 3.0$  & $0.933 \pm 0.002$ \\
& $E_{0.50}$ & $5021.3 \pm 36.5$ & $14.3 \pm 3.2$  & $0.934 \pm 0.000$ \\
& $E_{0.60}$ & $5047.3 \pm 29.9$ & $23.7 \pm 4.2$  & $0.930 \pm 0.001$ \\
& $E_{0.65}$ & $5032.7 \pm 28.4$ & $32.3 \pm 5.5$  & $0.926 \pm 0.003$ \\
\bottomrule
\end{tabular}
\end{table*}

\begin{table*}[t]
\centering
\caption{View-level object recovery using the method-specific Pareto and Exposure detectors on DarkFace. Correct GT is the number of
annotated objects recovered by the indicated view. View-exclusive GT is the number recovered by that view but by no other view within the corresponding Raw-plus-enhanced representation set. Mean pairwise Jaccard measures the average overlap between the recovered-object set of the indicated view and those of the other views in the same set. The Pareto and Exposure sections use their respective method-specific detectors; consequently, each Raw rows is therefore the baseline for its corresponding detector and enhanced family. Values are reported as mean $\pm$ standard deviation over three detector seeds.}
\label{tab:view_diversity_DarkFace}
\small
\setlength{\tabcolsep}{8pt}
\begin{tabular}{llrrr}
\toprule
Family & View &
Correct GT &
View-exclusive GT &
Mean pairwise Jaccard \\
\midrule
Pareto
& Raw   & $2887.7 \pm 26.3$ & $195.0 \pm 11.1$ & $0.721 \pm 0.006$ \\
& $Y_0$ & $3021.0 \pm 34.8$ & $25.0 \pm 4.4$   & $0.838 \pm 0.002$ \\
& $Y_1$ & $2994.3 \pm 28.7$ & $28.7 \pm 4.0$   & $0.830 \pm 0.004$ \\
& $Y_2$ & $3041.7 \pm 34.1$ & $18.0 \pm 8.2$   & $0.844 \pm 0.001$ \\
& $Y_3$ & $3153.7 \pm 34.8$ & $18.7 \pm 6.7$   & $0.850 \pm 0.003$ \\
& $Y_4$ & $3172.3 \pm 12.1$ & $64.3 \pm 5.9$   & $0.825 \pm 0.004$ \\
\midrule
Exposure
& Raw        & $3174.7 \pm 50.1$ & $251.0 \pm 10.4$ & $0.815 \pm 0.002$ \\
& $E_{0.35}$ & $2839.0 \pm 48.1$ & $15.7 \pm 5.1$   & $0.870 \pm 0.003$ \\
& $E_{0.45}$ & $2892.3 \pm 32.7$ & $23.3 \pm 4.5$   & $0.875 \pm 0.002$ \\
& $E_{0.50}$ & $2874.3 \pm 30.7$ & $21.3 \pm 1.5$   & $0.871 \pm 0.002$ \\
& $E_{0.60}$ & $2857.3 \pm 45.8$ & $19.3 \pm 3.8$   & $0.869 \pm 0.002$ \\
& $E_{0.65}$ & $2820.3 \pm 35.6$ & $14.0 \pm 2.6$   & $0.870 \pm 0.002$ \\
\bottomrule
\end{tabular}
\end{table*}

\begin{table*}[t]
\centering
\caption{View-level object recovery using the method-specific Pareto and Exposure detectors on LLVIP dataset. Correct GT is the number of annotated objects recovered by the indicated view. View-exclusive GT is the number recovered by that view but by no other view within the corresponding Raw-plus-enhanced representation set. Mean pairwise Jaccard measures the average overlap between the recovered-object set of the indicated view and those of the other views in the same set. The Pareto and Exposure sections use their respective method-specific detectors; consequently, each Raw rows is therefore the baseline for its corresponding detector and enhanced family. Values are reported as mean $\pm$ standard deviation over three detector seeds.}
\label{tab:view_diversity_llvip}
\small
\setlength{\tabcolsep}{8pt}
\begin{tabular}{llrrr}
\toprule
Family & View &
Correct GT &
View-exclusive GT &
Mean pairwise Jaccard \\
\midrule
Pareto
& Raw   & $7248.3 \pm 18.9$ & $144.7 \pm 9.0$ & $0.945 \pm 0.001$ \\
& $Y_0$ & $7202.7 \pm 49.6$ & $2.3 \pm 2.1$   & $0.973 \pm 0.000$ \\
& $Y_1$ & $7173.0 \pm 48.8$ & $19.3 \pm 2.3$  & $0.966 \pm 0.000$ \\
& $Y_2$ & $7188.7 \pm 53.4$ & $5.0 \pm 2.6$   & $0.973 \pm 0.000$ \\
& $Y_3$ & $7202.3 \pm 36.9$ & $10.0 \pm 5.3$  & $0.972 \pm 0.001$ \\
& $Y_4$ & $7224.3 \pm 61.3$ & $8.0 \pm 4.4$   & $0.973 \pm 0.001$ \\
\midrule
Exposure
& Raw        & $7100.7 \pm 29.2$ & $39.0 \pm 2.6$ & $0.962 \pm 0.002$ \\
& $E_{0.35}$ & $7080.0 \pm 14.0$ & $9.7 \pm 1.5$  & $0.967 \pm 0.002$ \\
& $E_{0.45}$ & $7093.0 \pm 24.4$ & $12.3 \pm 2.5$ & $0.968 \pm 0.002$ \\
& $E_{0.50}$ & $7089.3 \pm 22.1$ & $12.0 \pm 2.0$ & $0.968 \pm 0.001$ \\
& $E_{0.60}$ & $7095.0 \pm 29.6$ & $19.7 \pm 6.1$ & $0.964 \pm 0.002$ \\
& $E_{0.65}$ & $6982.3 \pm 26.4$ & $26.7 \pm 6.5$ & $0.953 \pm 0.001$ \\
\bottomrule
\end{tabular}
\end{table*}

\section{WBF sensitivity analysis}
Fig.~\ref{fig:wbf_sensitivity} shows that the candidate-score threhold has a stronger effect that the box-matching threshold, with $0.001$ consistently producing the highest performance. Pareto and Exposure mAP$_{50}$ peak at box-matching thresholds of $0.50$ and $0.45$, respectively, whereas mAP$_{50:95}$ is highest at $0.65$ for both families. Our adopted configuration $(0.55,0.001)$ remains within the $0.0011$ mAP$_{50}$ of the Pareto and  $0.0001$ of the Exposure. This shows that the mAP$_{50}$ results are not dependent on narrowly tuned WBF threshold, although with mAP$_{50:95}$, stricter box matching would be preferable.

For each run, the false-positive rate per image is computed as
\begin{equation}
\operatorname{FP/image}
=
\frac{N_{\mathrm{FP}}}{N_{\mathrm{test}}},
\label{eq:fp_per_image}
\end{equation}
where $N_{\mathrm{FP}}$ is the total number of false-positive
detections and $N_{\mathrm{test}}$ is the number of evaluated test
images. Accordingly, the reported mean and standard deviation are
\begin{equation}
\mu_{\mathrm{FP/image}}
=
\frac{\mu_{\mathrm{FP}}}{N_{\mathrm{test}}},
\qquad
\sigma_{\mathrm{FP/image}}
=
\frac{\sigma_{\mathrm{FP}}}{N_{\mathrm{test}}}.
\label{eq:fp_per_image_summary}
\end{equation}

\begin{table*}[t]
\centering
\caption{Test performance after validation-guided Pareto representation selection. Candidate representations were selected on the validation split using a frozen Raw-trained YOLO11n detector, after which new compact detectors were trained using balanced Raw+selected-representation schedules. Raw reference, Compact Pareto, and Complete Pareto denote independently trained Raw-only,
Raw+selected-representation, and Raw+$Y_0$--$Y_4$ detectors, respectively. Compact and complete predictions were fused using WBF.
Results are mean $\pm$ standard deviation over three detector-training seeds.}
\label{tab:compact_selection}
\setlength{\tabcolsep}{8pt}
\renewcommand{\arraystretch}{1.12}
\begin{tabular}{llcccc}
\toprule
Dataset & Configuration & Test views & Detector passes
& $\mathrm{mAP}_{50}$ & $\mathrm{mAP}_{50:95}$ \\
\midrule
ExDark
& Raw reference     & Raw               & 1 & $0.6636\pm0.0065$ & $0.4076\pm0.0040$ \\
& Compact Pareto    & Raw+$Y_4$         & 2 & $0.6634\pm0.0042$ & $0.4010\pm0.0027$ \\
& Complete Pareto   & Raw+$Y_0$--$Y_4$ & 6 & $0.6807\pm0.0044$ & $0.4106\pm0.0029$ \\
\midrule
Dark Face
& Raw reference     & Raw               & 1 & $0.4802\pm0.0035$ & $0.1997\pm0.0013$ \\
& Compact Pareto    & Raw+$Y_1$         & 2 & $0.4477\pm0.0044$ & $0.1742\pm0.0025$ \\
& Complete Pareto   & Raw+$Y_0$--$Y_4$ & 6 & $0.4749\pm0.0008$ & $0.1917\pm0.0003$ \\
\midrule
LLVIP-visible
& Raw reference     & Raw               & 1 & $0.8798\pm0.0092$ & $0.5004\pm0.0072$ \\
& Compact Pareto    & Raw+$Y_4$         & 2 & $0.8883\pm0.0061$ & $0.4973\pm0.0062$ \\
& Complete Pareto   & Raw+$Y_0$--$Y_4$ & 6 & $0.8814\pm0.0014$ & $0.4987\pm0.0035$ \\
\bottomrule
\end{tabular}
\end{table*}
\begin{table*}[t]
\centering
\caption{Repeated-run ablation of the noise-awareness components on ExDark. The gated LE-CE variant contains no noise
awareness, while each partial variant activates only the indicated component. $R_{\mathrm{res}}$ denotes the dark-region residual-variation ratio, for which values closer to $1$ indicate less change relative to the Raw image. Results are reported as mean $\pm$ standard deviation over three seeds. Bold indicates the most favourable mean in each column.}
\label{tab:noise_awareness_ablation}
\small
\setlength{\tabcolsep}{7pt}
\begin{tabular}{lccccc}
\toprule
Variant
& $R_{\mathrm{res}}\rightarrow1$
& Precision
& Recall
& $\mathrm{mAP}_{50}$
& $\mathrm{mAP}_{50:95}$ \\
\midrule
Gated LE--CE (no noise awareness)
& $1.185\pm0.024$
& $0.7193\pm0.0106$
& $0.6013\pm0.0091$
& $0.6627\pm0.0015$
& $0.4020\pm0.0010$ \\

LE noise awareness only
& $1.144\pm0.013$
& $0.7323\pm0.0169$
& $0.5980\pm0.0122$
& $0.6640\pm0.0010$
& $0.4030\pm0.0010$ \\

CE noise awareness only
& $1.139\pm0.024$
& $0.7240\pm0.0123$
& $0.5990\pm0.0087$
& $0.6623\pm0.0015$
& $0.4017\pm0.0006$ \\

Noise-aware loss only
& $1.185\pm0.016$
& $0.7280\pm0.0095$
& $0.5963\pm0.0038$
& $0.6623\pm0.0015$
& $0.4020\pm0.0017$ \\

Full noise-aware LE--CE
& $1.144\pm0.036$
& $0.7200\pm0.0046$
& $0.6037\pm0.0015$
& $0.6613\pm0.0006$
& $0.4027\pm0.0012$ \\
\bottomrule
\end{tabular}
\end{table*}

\end{document}